\documentclass[10pt]{article} %

\usepackage[accepted]{tmlr}

\def\month{12}
\def\year{2026}
\def\openreview{\url{https://openreview.net/forum?id=XaSQi4jgZC}}

\usepackage{amsmath,amsfonts,bm}

\def\eqref#1{equation~\ref{#1}}

\def\1{\bm{1}}

\DeclareMathAlphabet{\mathsfit}{\encodingdefault}{\sfdefault}{m}{sl}
\SetMathAlphabet{\mathsfit}{bold}{\encodingdefault}{\sfdefault}{bx}{n}

\newcommand{\R}{\mathbb{R}}

\usepackage{hyperref}
\usepackage{url}

\usepackage{subcaption}
\usepackage{ifthen}
\usepackage{xcolor}
\usepackage{algorithm,algpseudocode}
\usepackage{amsthm}
\usepackage{graphicx}
\usepackage{float}

\newtheorem{theorem}{Theorem}
\newtheorem{corollary}{Corollary}

\hypersetup{
  colorlinks=true,
  linkcolor=black,         %
  citecolor=blue,          %
  urlcolor=magenta         %
}

\newtheorem{lemma}{Lemma}

\newcommand{\off}{\text{off}}

\title{Hybrid Linear Bandits with Biased Offline Data}
\author{%
\name Kongchang Zhou \email 12631210@mail.sustech.edu.cn \\
\addr Southern University of Science and Technology
\AND
\name Zheshun Wu \email wuzhsh23@gmail.com \\
\addr Harbin Institute of Technology, Shenzhen
\AND
\name Bochao Li \email 12531179@mail.sustech.edu.cn \\
\addr Southern University of Science and Technology
\AND
\name Wei Chen \email weic@microsoft.com \\
\addr Microsoft Research, Beijing, China
\AND
\name Fang Kong\textsuperscript{*} \email kongf@sustech.edu.cn \\
\addr Southern University of Science and Technology
}

\begin{document}

\maketitle
\begingroup
\renewcommand{\thefootnote}{*} \footnotetext{Corresponding author.}
\endgroup

\begin{abstract}

Linear bandits have been extensively studied due to their broad applications and solid theoretical foundations. However, purely online algorithms often suffer from high exploration costs, while purely offline approaches critically depend on the quality of offline data. To bridge this gap, we study a hybrid setting where (biased) offline data is available before online learning. We propose Hybrid LinUCB, an algorithm that leverages both offline and online information by constructing two confidence ellipsoids to trade off bias against the size of offline data.
For $N$ offline action vectors $b_s\in\mathbb{R}^d$,
let $\Sigma_0=\sum_{s=1}^N b_sb_s^\top$ denote the
offline Gram matrix.
We derive regret upper bounds over $T$ online rounds
that capture the dependence on the eigenvalues
$\{\lambda_k(\Sigma_0)\}_{k=1}^d$ and on a valid bias
certificate $V\ge\|\theta_*-\theta^{\mathrm{off}}\|_2$,
where $\theta_*$ and $\theta^{\mathrm{off}}$ are the online
and offline reward parameters, respectively.
Compared with existing work, our analysis imposes weaker and more general assumptions on offline data while exhibiting stronger adaptability across regimes. Moreover, it recovers and unifies prior guarantees within a single theoretical framework.

\end{abstract}

\section{Introduction}

The bandit learning problem formulates a sequential decision process where an agent repeatedly interacts with an unknown environment~\citep{lattimore2020bandit, agrawal2012analysis}. At each time step, the agent submits an action and receives noisy feedback from the environment. A key challenge in bandit learning is the exploration–exploitation trade-off: the agent must balance exploiting actions known to generate high rewards with exploring uncertain alternatives that may be superior. This bandit learning model has been successfully applied in many real-world domains, such as recommendation systems~\citep{li2010contextual}, computational advertising~\citep{geng2021comparison}, and more~\citep{DBLP:journals/corr/abs-2108-04782,DBLP:conf/infocom/Wang0Z025}.

In classical bandit learning, the agent begins with no historical data, necessitating extensive exploration to identify the optimal action — a requirement that is often impractical in many real-world scenarios~\citep{kapp2006ethical}. However, before the online learning begins, the agent may access previously collected offline logs that contain data relevant to the unknown environment~\citep{DBLP:conf/nips/LiMS22,DBLP:journals/kais/OetomoPBR23}. Given that, a natural solution is to leverage offline datasets to reduce the reliance on online exploration, thereby enabling the faster identification of optimal actions. Numerous works have attempted to devise offline-to-online bandit learning methods for reducing the regret suffered in the online learning stage~\citep{shivaswamy2012multi, DBLP:journals/kais/OetomoPBR23, DBLP:journals/corr/abs-2507-02762, DBLP:conf/rlc/TanX24}.  Some recent works like warm-started LinUCB and warm-started Thompson sampling, leveraging offline datasets to accelerate online exploration in linear bandits~\citep{DBLP:journals/kais/OetomoPBR23}. There is another line of work called hybrid Reinforcement Learning (RL) focusing on leveraging offline datasets to enhance online exploration in Markov decision process (MDP)~\citep{DBLP:conf/rlc/TanX24, DBLP:conf/iclr/0001ZSBK023}.

However, most of these works assume that offline  and online data follow the same distribution, which is too strong in reality due to the widespread nature of distribution shifts~\citep{DBLP:conf/aistats/QuSPYW25}.
Recently, a MIN-UCB algorithm is proposed by~\citet{DBLP:conf/icml/CheungL24}
to address stochastic multi-armed bandits (MAB) with possibly biased offline datasets.
In parallel, for the tabular MDP setting,~\citet{DBLP:conf/aistats/QuSPYW25}
investigate a hybrid transfer RL problem where the offline MDP shifts from the online one,
and develop the HySRL method to tackle this challenge.
Nevertheless, these works primarily focus on the \emph{arm-level} (MAB) or
\emph{state-action level} (tabular MDP) structures.
In contrast, \emph{linear bandits inherently emphasize the geometry of the entire action space},
where arm-level analyses and techniques cannot be directly applied.
For instance, the proof strategies for LinUCB (linear bandits) versus UCB (MAB) differ fundamentally,
not only in regret upper bounds but also in lower bound constructions~\citep{lattimore2020bandit}.
As a result, existing hybrid methods provide only \emph{high-level inspiration}
(e.g., order-wise comparisons, intuitive use of offline data),
but not concrete techniques or transferable analyses for the linear bandit setting.

Moreover, as the number of arms grows, the benefits that such arm-level algorithms or analyses bring to online learning
become increasingly limited; in contrast, linear bandits directly exploit the underlying structure of the entire feature space
and thus do not suffer from this scalability issue.
A simple example illustrates this gap:
in MAB, having offline data on a subset of arms essentially reduces the number of online pulls needed for those arms.
By contrast, in linear bandits, offline samples from certain arms inform the \emph{entire feature space},
enabling more efficient global exploration rather than merely saving pulls on individual arms.
This further highlights that the linear bandit problem requires a fundamentally different analytical perspective,
distinct from existing works.

Based on these observations, we raise the following natural question:

\begin{center}
\textit{Can we design efficient linear bandit algorithms capable of utilizing offline datasets from a shifted linear model to accelerate online exploration in a target environment?}
\end{center}

In this paper, we provide an affirmative answer to this question by formulating a problem called hybrid linear bandits with biased offline data.
We summarize our contributions as follows:
\begin{itemize}
    \item \textbf{Algorithmic design.}
    We introduce a new ellipsoidal confidence set that incorporates biased offline data and propose the hybrid-LinUCB algorithm.
Let $d$ denote the feature dimension, $T$ the number
of online rounds, and $N$ the number of offline samples.
For offline actions $b_1,\ldots,b_N\in\mathbb{R}^d$,
define the offline Gram matrix
$\Sigma_0=\sum_{s=1}^N b_sb_s^\top$.
Let $\theta_*$ and $\theta^{\mathrm{off}}$ denote the online
and offline reward parameters, and let
$V\ge\|\theta_*-\theta^{\mathrm{off}}\|_2$ be a valid bias
certificate.
The constant $L$ bounds the Euclidean norms of all
online and offline actions.
We write $\lambda_k(\Sigma_0)$ for the $k$-th largest
eigenvalue, and $\lambda_{\min}(\Sigma_0)$ and
$\lambda_{\max}(\Sigma_0)$ for the smallest and largest
eigenvalues, respectively.
Our conditional expected regret, given the offline
actions, admits an upper bound of the form
    \begin{equation*}
    \tilde O\!\left(\min\{d\sqrt{T},\, \alpha_1,\, \alpha_2\}\right),
    \end{equation*}
    where
    \begin{equation*}{\label{eq:alpha_1:occ1}}
    \alpha_1=(\sqrt{\lambda_{\max}(\Sigma_0)}V+\sqrt{d})\sqrt{\frac{dT^2L^2}{TL^2+\lambda_{\min}(\Sigma_0)}},
    \end{equation*}
    \begin{equation*}{\label{eq:alpha_2:occ1}}
    \begin{split}
    \alpha_2
    &=\Big(\sqrt{\lambda_{\max}(\Sigma_0)}\,V+\sqrt{d}\Big)
     \sqrt{\,T \sum_{k=1}^{d} m_k\,},\\
    &m_k
    =\min\Bigg\{
     \ln\!\Big(1+\frac{T L^2}{\lambda_k(\Sigma_0)}\Big),
     \; 1
    \Bigg\},
    \end{split}
    \end{equation*}
When $\lambda_k(\Sigma_0)=0$, we use the convention
$m_k=1$.
The term $\widetilde{O}(d\sqrt{T})$ is the standard
purely online regret guarantee under the rate convention
specified in Section~4.
Taking the minimum preserves this upper-bound rate,
while the offline-dependent terms quantify possible
improvements from offline data.
This guarantee concerns regret upper bounds; it does
not assert that the algorithm incurs less regret than
a purely online baseline on every instance.
    To the best of our knowledge, this is the first work that \textbf{simultaneously achieves} all of the following theoretical guarantees within a unified framework:

\hypertarget{guarantee:i}{(i)} it provides regret guarantees in the presence of biased offline data~\citep{DBLP:journals/corr/abs-2507-02762,DBLP:conf/icml/CheungL24};

\hypertarget{guarantee:ii}{(ii)} it explicitly characterizes the benefit of offline data at a per-dimension level through the spectrum of the offline Gram matrix~\citep{vijayan2025regret};

\hypertarget{guarantee:iii}{(iii)} it fully recovers the standard purely online linear bandit regret when offline data is absent or uninformative~\citep{vijayan2025regret};

\hypertarget{guarantee:iv}{(iv)} it guarantees strict improvement whenever the offline data is unbiased or sufficiently informative~\citep{vijayan2025regret,DBLP:conf/icml/CheungL24};

\hypertarget{guarantee:v}{(v)} it accommodates arbitrary fixed offline datasets without imposing i.i.d. or sampling assumptions, with the distributional analysis emerging as a specialization under additional structure~\citep{DBLP:journals/corr/abs-2507-02762,DBLP:conf/icml/CheungL24}.

    A brief overview is provided in Table~\ref{table1}, and further details are given in Section~\ref{sec:regret_analysis}.

    \item \textbf{Refined bias--quality tradeoff.}
    Compared with prior work on hybrid biased MAB~\citep{DBLP:conf/icml/CheungL24}, our regret bound captures a more refined dependence on the offline data via the term $ \sqrt{\tfrac{\lambda_{\max}(\Sigma_0)}{T+\lambda_{\min}(\Sigma_0)}}\, VT,$
    which directly quantifies the tradeoff between the offline data quality (size and structure) and the bias magnitude.
    Intuitively, a large $\lambda_{\max}(\Sigma_0)$ indicates strong coverage in certain directions, but also amplifies the effect of bias if it is concentrated there; in contrast, a large $\lambda_{\min}(\Sigma_0)$ reflects uniform coverage across directions, mitigating the impact of bias and enhancing robustness.

    \item \textbf{Analysis framework.}
    We provide a new analytical framework for hybrid linear bandits that refines matrix-norm based arguments in two complementary ways.
    First, instead of relying on aggregate quantities such as $\det(\Sigma_t)/\det(\Sigma_0)$ in LinUCB~\citep{lattimore2020bandit}, we show how the per-round action norm $\|a_t\|_{(\Sigma_t+\Sigma_0)^{-1}}$ can be decomposed across individual eigen-directions, thereby revealing how offline data contribute to exploration in each dimension.
    Second, we decompose the estimation error $\|\hat{\theta}-\theta^\ast\|_{\Sigma}$ into additive contributions from bias, online noise, offline noise, and regularization.
    These two perspectives offer a unified way to interpret the role of offline data and providing a bridge to link the bias $V$ and the quality of offline data~$\lambda_i(\Sigma_0)$, yield richer results when specialized to hybrid MAB.

    \item \textbf{Lower bound.}
We construct hard instances and establish a spectral
lower bound that jointly accounts for offline coverage, action
geometry, and directional bias budgets.
The bound reveals how offline--online mismatch limits the
benefit of offline information along individual eigendirections.

    \item \textbf{Empirical validation.} We complement our theory with numerical simulations that compare hybrid-LinUCB against pure online and unbiased hybrid baselines. The results confirm our theoretical predictions: hybrid-LinUCB consistently benefits from offline data while remaining robust to bias.
\end{itemize}

Section~\ref{sec:problem_setup} introduces the setting of hybrid linear bandits with biased offline data together with our assumptions.
Section~\ref{sec:algorithm} presents the algorithmic design and underlying intuition, and Section~\ref{sec:regret_analysis} develops the regret bounds and compares them with prior work.
Section~\ref{sec:exp} presents the experimental results, and Section~\ref{sec:conclusion} concludes.
Related work, the main ideas of the proofs and detailed proofs are deferred to the Appendix.

\begin{table}[h]
\centering
\caption{Comparison with the most related works.}
\label{table1}
\begin{tabular}{cccccc}
\hline
& \hyperlink{guarantee:i}{(i)}
& \hyperlink{guarantee:ii}{(ii)}
& \hyperlink{guarantee:iii}{(iii)}
& \hyperlink{guarantee:iv}{(iv)}
& \hyperlink{guarantee:v}{(v)}
\\ \hline
\cite{DBLP:conf/icml/CheungL24}   & $\checkmark$  & $\times$ & $\times$ & $\checkmark$  & $\checkmark$ \\ \hline
\cite{vijayan2025regret}  & $\times$ & $\checkmark$ & $\checkmark$ & $\checkmark$   & $\times$ \\ \hline
\cite{DBLP:journals/corr/abs-2507-02762}   & $\checkmark$  & $\times$ & $\times$ & $\times$  & $\checkmark$ \\ \hline
ours            & $\checkmark$ & $\checkmark$ & $\checkmark$ & $\checkmark$  & $\checkmark$ \\ \hline
\end{tabular}
\end{table}

\section{Problem Setup}\label{sec:problem_setup}

\paragraph{Notation.}
For any vector $a \in \mathbb{R}^d$ and any symmetric positive semidefinite matrix $A \in \mathbb{R}^{d\times d}$, we write $\|a\| := \sqrt{a^\top a}$, $\|a\|_A := \sqrt{a^\top A a}$. $\lambda_{\max}(A),\lambda_{\min}(A),\lambda_k(A)$ denote the largest, the smallest, and the $k$-th largest eigenvalue of matrix $A$, respectively.

\subsection{Online Model}

We consider the hybrid linear bandits problem, which extends the classical linear bandit setting.
At each round $t$, the learner selects an action $a_t \in \mathcal{A} \subset \mathbb{R}^d$
(where $\mathcal{A}$ may be finite or infinite) and observes a stochastic reward
\[
x_t = \langle a_t, \theta_* \rangle + \eta_t,
\qquad t = 1,2,\dots,T,
\]
where $\theta_* \in \mathbb{R}^d$ is an unknown parameter and
$\{\eta_t\}_{t=1}^T$ are i.i.d.\ zero-mean $1$-sub-Gaussian noise variables.

\subsection{Offline Dataset}

Prior to the online interaction, the learner is granted access to an offline dataset $\mathcal{D}_0 = \{(b_s, y_s)\}_{s=1}^N,$
where $b_s \in \mathcal{A}$ is an action and $y_s$ is the corresponding feedback.
We assume the offline feedback follows a linear structure:
\[
y_s = \langle b_s, \theta^{\mathrm{off}} \rangle + \eta_s,
\qquad s = 1,\dots,N,
\]
where $\theta^{\mathrm{off}} \in \mathbb{R}^d$ may differ from $\theta_*$,
and $\{\eta_s\}_{s=1}^N$ are i.i.d.\ zero-mean $1$-sub-Gaussian noise variables.
Moreover, $\{\eta_t\}$ and $\{\eta_s\}$ are mutually independent and
independent of the learner’s actions.

We emphasize that throughout the paper the reward noise is always assumed
to be random and i.i.d.; the distinction introduced later concerns only whether
the offline actions $\{b_s\}_{s=1}^N$ are treated as fixed or random.
Overall, an instance of the problem is defined as
$I = \{\mathcal{D}_0, \theta^{\mathrm{off}}, \theta_*, T\}.$

\subsection{Regret Notions}

Let $a^* := \arg\max_{a \in \mathcal{A}} \langle a, \theta_* \rangle$
denote the optimal action under the true parameter.
The cumulative regret after $T$ rounds is
\[
R_T=\operatorname{Reg}(T) := \sum_{t=1}^T
\bigl( \langle a^*, \theta_* \rangle - \langle a_t, \theta_* \rangle \bigr).
\]

We distinguish two regret formulations depending on whether the offline
action sequence $\{b_s\}_{s=1}^N$ is treated as fixed or random.

\paragraph{Dataset-Conditional Regret.}

In the first setting, the offline actions $\{b_s\}_{s=1}^N$ are treated as fixed and arbitrary.
The regret is defined conditionally on the realized dataset:
\[
\mathbb{E}[R_T \mid \{b_s\}_{s=1}^N].
\]
The expectation is taken over the reward noise and the algorithm,
but not over the offline actions.
Under this formulation, the regret bound may depend explicitly on
dataset-dependent quantities such as the empirical covariance matrix
$\Sigma_0 := \sum_{s=1}^N b_s b_s^\top$
or arm-wise sample counts.
The guarantee holds uniformly for every realization of $\mathcal{D}_0$. This formulation is consistent with prior analyses of hybrid MAB~\citep{DBLP:conf/icml/CheungL24},
where regret bounds are derived conditional on the realized offline dataset and depend explicitly on dataset-specific quantities.

\paragraph{Distribution-Averaged Regret.}

In the second setting, we assume the offline actions are sampled from
a distribution $\mathcal{D}$ (e.g., induced by a stationary expert policy),
while the reward noise remains i.i.d.\ as before.
The regret is defined as
\[
\mathbb{E}_{b_s \sim\mathcal{D}} \big[ R_T \big],
\]
where the outer expectation is taken over the randomness of the offline dataset.

In this case, the regret bound can depend only on global quantities such as
the total sample size $N$ and distributional parameters associated with $\mathcal{D}$,
rather than realization-specific statistics. Such distribution-averaged formulations have also appeared in the analysis
of offline combinatorial bandits~\citep{liu2025offline}, where guarantees are stated
in expectation over the data-generating distribution.

\paragraph{Relation and Modeling Implications.}

The dataset-conditional formulation is strictly stronger in a worst-case sense,
as it provides guarantees for every realization of the offline dataset.
Taking expectation over the dataset immediately yields the
distribution-averaged regret, whereas the converse does not hold.

From a modeling perspective, the conditional formulation makes the weakest
assumptions on the data collection process and is applicable to arbitrary
offline datasets, including those that may not admit a well-specified
behavioral distribution. It therefore provides robust, instance-dependent
guarantees that explicitly reflect dataset-specific characteristics.

In contrast, the distribution-averaged formulation relies on stronger
assumptions on the data-generating mechanism, but often leads to cleaner
and more interpretable bounds expressed in terms of global quantities
such as the sample size and distributional parameters.
This viewpoint is particularly natural when the offline data is generated
by a stationary behavior policy or expert.

The distinction clarifies two complementary perspectives on hybrid linear
bandits with offline data: a robust, instance-level analysis and a
distributional, average-case analysis. Both viewpoints are meaningful,
and separating them helps isolate the precise role of the offline data
assumptions in the resulting regret guarantees.
In our analysis, Theorem~\ref{th1} corresponds to the dataset-conditional
(instance-level) guarantee, while Corollary~\ref{corollary1} provides the
distribution-averaged (average-case) counterpart under additional
assumptions on the data-generating distribution.

\subsection{Impossible Result for Offline to Online Learning}
After introducing the online and offline models, a natural question is whether the offline data can be used in a uniformly safe and beneficial way. Ideally, an algorithm should satisfy two desiderata simultaneously: it should be no worse than a pure-online linear bandit algorithm under arbitrary offline-online mismatch, while achieving an improvement when the offline model is sufficiently informative. However, such a guarantee is impossible without any prior knowledge about the discrepancy between the offline and online models. This impossibility has been shown in biased hybrid multi-armed bandits, where no non-anticipatory policy can simultaneously improve over vanilla UCB in the well-aligned case and retain the vanilla UCB guarantee under general offline-online shifts without additional information on the bias \citep{DBLP:conf/icml/CheungL24}. A similar phenomenon has also been observed in hybrid transfer reinforcement learning, where shifted-dynamics data cannot reduce the target-domain sample complexity in the worst case unless prior information about the dynamics shift is available \citep{DBLP:conf/aistats/QuSPYW25}.

The same obstruction also applies to our linear bandit setting. Indeed, stochastic multi-armed bandits are a special case of stochastic linear bandits by taking the action set as the canonical basis vectors. Therefore, if one could design a hybrid linear bandit algorithm that safely exploits arbitrary offline data without any discrepancy information, then the same algorithm would contradict the impossibility result for biased hybrid multi-armed bandits. We provide a formal reduction in Appendix~\ref{app:impossibility}. This motivates the need for auxiliary information beyond the offline dataset.

\subsection{Bias upper bound and Boundedness.}
We assume that the discrepancy is bounded in $\ell_2$ norm to characterize the overall magnitude of bias in a global sense:
\[
   \|\theta_* - \theta^{\mathrm{off}}\| \;\le\; V, \text{ where }V\in R^+ .
\]

Moreover, we assume $\|a\|\le L$ for all $a\in\mathcal{A}$ (hence $\|b_s\|\le L$) and $\|\theta_*\|,~\|\theta^{\text{off}}\|\ \le S$.

Assumptions in the form of an upper bound such as $V$ are common in learning problems under distribution shifts.
Here, $V$ does not reveal the target parameter; instead, it provides a coarse certificate of how far the offline model may deviate from the online model.
Related forms of discrepancy information have been used in supervised learning with multiple sources~\citep{crammer2008learning}, stochastic optimization under heterogeneous environments~\citep{besbes2022beyond}, distributionally robust contextual bandits~\citep{si2023distributionally}, and multi-task bandit learning~\citep{wang2021multitask}.
In these settings, source dissimilarities, heterogeneity radii, ambiguity sets, or task-similarity bounds are often introduced to control the effect of distributional mismatch.
In practice, such quantities can be specified from domain knowledge, estimated from validation data, or calibrated through statistical procedures.
For example, robust Wasserstein profile inference provides tools for selecting the size of uncertainty regions in distributionally robust learning problems~\citep{blanchet2019robust}.
These examples suggest that assuming a valid bias certificate $V$ is a standard and practically meaningful way to mitigate negative transfer when leveraging offline data.

\section{Hybrid LinUCB Algorithm}\label{sec:algorithm}

In this section, we present our proposed hybrid LinUCB algorithm (Algorithm \ref{alg:hybrid-linucb}) that adaptively balances the use of offline data to enhance the efficiency of online learning.

\begin{algorithm}
\caption{H-LinUCB with Intersected Confidence Sets}
\label{alg:hybrid-linucb}
\begin{algorithmic}[1]
\Require action set $\mathcal{A}\subseteq\mathbb{R}^d$; offline data $D_0=\{(b_s,y_s)\}_{s=1}^N$; regularization $\lambda>0$; confidence $\delta\in(0,1)$
\State $\Sigma_{1,N} \gets \lambda I+ \sum_{s=1}^N b_s b_s^\top, \hat \theta_{1,N}=\Sigma_{1,N}^{-1}\sum_{s=1}^N b_s y_s, \Sigma_1 = \lambda I, \hat\theta_1=\mathbf{0}$
\For{$t=1,2,\ldots,T$}
    \State compute $\sqrt{\beta_t} $ and $\sqrt{\beta_{t,N}}$ defined in Lemma~\ref{lemma1}
    \State \textbf{Action selection:}
    \State $a_t \gets \arg\max_{a\in\mathcal{A}} \Big\{
        U^{\mathrm{int}}_{t}(a) \Big\}$ where \label{line:selection}
        \begin{equation}
U^{\mathrm{int}}_{t}(a)
=
\min\left\{
\underbrace{
\langle a,\hat{\theta}_{t}\rangle
+\sqrt{\beta_{t}}\lVert a\rVert_{\Sigma_{t}^{-1}}
}_{\text{online UCB}},
\;
\underbrace{
\langle a,\hat{\theta}_{t,N}\rangle
+\sqrt{\beta_{t,N}}\lVert a\rVert_{\Sigma_{t,N}^{-1}}
}_{\text{hybrid UCB}}
\right\}.
\label{eq:def:Uint}
\end{equation}
    \State Pull $a_t$ and observe $x_t$
    \State $\Sigma_{t+1} \gets \Sigma_{t}+a_t a_t^{\top}, \quad \hat \theta_{t+1}  \gets \Sigma_{t+1}^{-1}\sum_{s=1}^t a_s x_s $ \label{line:sta:online}
    \State $\Sigma_{t+1,N} \gets \Sigma_{t,N}+a_ta_t^{\top},~  \hat \theta_{t+1,N}  \gets \Sigma_{t+1,N}^{-1}\left(\sum_{s=1}^N b_s y_s +\sum_{s=1}^t a_s x_s \right) $ \label{line:sta:hybrid}
\EndFor
\end{algorithmic}
\end{algorithm}

For each round $t\ge 1$, define the regularized design matrices
$\Sigma_t
=
\lambda I+\sum_{s=1}^{t-1}a_sa_s^\top,~
\Sigma_{t,N}
=
\Sigma_t+\Sigma_0$
. These matrices use the information available before
selecting $a_t$. In particular,
$\Sigma_1=\lambda I$ and $\Sigma_{1,N}=\lambda I+\Sigma_0$.
Let $\hat{\theta}_t$ and $\hat{\theta}_{t,N}$ denote the
corresponding ridge estimators in Algorithm~1.
We construct the confidence sets
$C_t^{\mathrm{on}}$ and $C_t^{\mathrm{hyb}}$ as follows:
\begin{align*}
&\mathcal C^{\mathrm{on}}_t=\{\theta:\|\theta-\hat\theta_t\|_{\Sigma_t}\le\sqrt{\beta_t}\},~\mathcal C^{\mathrm{hyb}}_t=\{\theta:\|\theta-\hat\theta_{t,N}\|_{\Sigma_{t,N}}\le\sqrt{\beta_{t,N}}\}.
\end{align*}
The following lemma shows that by choosing an appropriate confidence radius, the real reward parameter will fall into the confidence sets with high probability.

{
\begin{lemma}\label{lemma1}
Choosing the confidence radius
\begin{align*}\label{eq:beta}
\begin{split}
&\sqrt{\beta_t} = \sqrt{\lambda} S + \sqrt{2 \log(\frac{{2}}{\delta}) + d \cdot \log\!\left(\tfrac{d\lambda + tL^2}{d\lambda}\right)}, \sqrt{\beta_{t,N}} = \sqrt{\lambda_{\max}(\Sigma_0)}V+\sqrt{\beta_t}+\sqrt{\beta_N}\,.
\end{split}
\end{align*}
It holds that
$\Pr(\theta_*\in \mathcal C^{\mathrm{on}}_t\cap\mathcal C^{\mathrm{hyb}}_t~{\text{for all}~t=1,...,T|b_1,...,b_N})\ge 1-\delta$.
\end{lemma}
}

The algorithm would then select the arm with the highest upper confidence bounds, i.e., $a_t \in \arg\max_{a\in\mathcal A} U^{\mathrm{int}}_t(a)$ (Line \ref{line:selection}), where $U^{\mathrm{int}}_t(a)$ is defined as the minimum of two UCB estimates: one based solely on online data and the other incorporating both online and offline data (\eqref{eq:def:Uint}).

Recall that the hybrid ellipsoid is
$
\mathcal C^{\text{hyb}}_t \;=\;\Big\{\theta:\;\|\theta-\hat\theta_{t,N}\|_{\Sigma_{{t},N}}\le \sqrt{\beta_{t,N}}\Big\},
\text{where}~\Sigma_{{t},N}=\Sigma_{{t}}+\Sigma_0,
$
and the proof of Lemma~1 in Appendix~D.1 establishes
the following deterministic decomposition:
\begin{equation*}
\small
\|\hat{\theta}_{t,N}-\theta^\ast\|_{\Sigma_{{t},N}}
\le
\underbrace{
\sqrt{\lambda_{\max}(\Sigma_0)}
\|\theta^\ast-\theta^{\mathrm{off}}\|
}_{\textbf{bias}}
+
\underbrace{
\left\|\sum_{s=1}^{t-1} a_s\eta_s\right\|_{\Sigma_{{t}}^{-1}}
}_{\textbf{online}}
+
\underbrace{
\left\|\sum_{s=1}^{N} b_s\eta'_s\right\|_{{(\lambda I+\Sigma_0)}^{-1}}
}_{\textbf{offline}}
+
\underbrace{
\sqrt{\lambda}\|\theta^\ast\|
}_{\textbf{ridge}} .
\end{equation*}

That is, the radius naturally decomposes into \emph{bias}, \emph{online noise}, \emph{offline noise} and the \emph{ridge} term (more computational details are provided in Appendix~\ref{proof of lemma1}).
This decomposition is conceptually unavoidable: if we decide to exploit offline data in estimation,
we must (i) pay an extra variance term arising from the offline responses and (ii) protect against the
possible shift $\theta^\ast\neq\theta_{\off}$ by inflating the radius with a bias term.

\textbf{“Is the hybrid radius always larger than the online one?”}
Indeed, compared to the pure-online radius $\sqrt{\beta_t}$, the hybrid radius contains two additional
addends (bias and offline noise). This, however, does \emph{not} mean the hybrid UCB is always looser.
The arm-level uncertainty that drives decisions is the product
\[
\underbrace{\sqrt{\beta_{t,N}}}_{\text{radius inflation}}
\;\times\;
\underbrace{\|a\|_{\Sigma_{{t},N}^{-1}}}_{\text{geometry (variance) shrinkage}}
\text{vs}~~
\sqrt{\beta_t}\,\|a\|_{\Sigma_{{t}}^{-1}}.
\]
While $\sqrt{\beta_{t,N}}\!\ge\!\sqrt{\beta_t}$,
{the geometry is no less favorable}:~since $\Sigma_{{t},N}\succeq \Sigma_{{t}}$,
\[
\|a\|_{\Sigma_{{t},N}^{-1}} \;\le\; \|a\|_{\Sigma_{{t}}^{-1}}\qquad(\forall a\in\R^d).
\]
More precisely, letting $C_t=\Sigma_{{t}}^{-1/2}\Sigma_0\Sigma_{{t}}^{-1/2}=U_t\operatorname{diag}(\lambda_{1,t},\ldots,\lambda_{d,t})U_t^\top$ be an eigendecomposition with \(U_t\) orthogonal and eigenvalues
$\{\lambda_{k,t}\}_{k=1}^d$, and writing $a$ in the corresponding basis gives the spectral identity
\[
a^\top(\Sigma_{{t}}\!+\!\Sigma_0)^{-1}a
=\sum_{k=1}^d \frac{\gamma_{k,t}^2}{1+\lambda_{k,t}},
~
\gamma_{k,t}=(U_t^\top \Sigma_{{t}}^{-1/2}a)_k,
\]
so each direction $k$ is shrunk by a factor $\tfrac{1}{1+\lambda_{k,t}}$.
Hence offline coverage (large $\lambda_{k,t}$) \emph{reduces} the prediction variance exactly
along the directions where $\Sigma_0$ is strong. This shrinkage can more than offset the extra terms in
$\sqrt{\beta_{t,N}}$.

\textbf{Centering effect (why $\hat\theta_{t,N}$ helps).}
Besides width, the UCB also depends on the center. The hybrid estimator
$\hat\theta_{t,N} \;=\; \Sigma_{{t},N}^{-1}\!\left(\sum_{s=1}^{N} b_sy_s+\sum_{s=1}^{t-1} a_sx_s\right)$
aggregates \emph{more information} than the pure-online one.
For every valid bias certificate $V$, Lemma~1 gives,
on its joint confidence event,
\[
\|\hat\theta_{t,N}-\theta_\ast\|_{\Sigma_{{t},N}}
\;\le\; \sqrt{\lambda_{\max}(\Sigma_0)}\,V + \sqrt{\beta_t}+\sqrt{\beta_N},
\]

{\color{black}
and the first term vanishes when $V=0$.
By Cauchy--Schwarz, multiplying the right-hand side by
$\|a\|_{\Sigma_{t,N}^{-1}}$ bounds the prediction error
$|\langle a,\hat{\theta}_{t,N}-\theta_*\rangle|$.
Thus, geometric shrinkage can offset the additional
radius terms, while a smaller valid $V$ makes this
trade-off more favorable.
This does not imply that the realized hybrid estimate
is always closer to $\theta_*$.
The full UCB comparison also depends on the two centers.
Nevertheless, on the same confidence event, optimism
bounds the instantaneous regret by twice the minimum
of the online and hybrid confidence widths, as shown
in Appendix~E.1.
}

\textbf{Summary.}
The hybrid radius explicitly captures the trade-off between offline coverage (sample size and
directional structure encoded by $\Sigma_0$) and bias $V$.
{\color{black}
When coverage is strong and the bias certificate is small,
geometric shrinkage can yield a smaller hybrid confidence
width, while the minimum-of-two rule preserves the
online regret guarantee for every valid certificate.
}

More specifically:
\begin{itemize}
\item {\color{black}
If offline coverage reduces
$\|a\|_{\Sigma_{t,N}^{-1}}$ sufficiently to offset the
larger radius, the hybrid confidence width is smaller
than its online counterpart.
A smaller valid $V$ makes this condition easier to satisfy.
}
\item If $V$ is \emph{large} and $\Sigma_0$ is also large, the inflation
$\sqrt{\lambda_{\max}(\Sigma_0)}\,V$ indicates offline data may be misleading.
{\color{black}
Regardless of whether the hybrid term improves the bound,
the online regret guarantee is retained through the minimum-of-two-UCB rule.
}

\end{itemize}

Overall, although the hybrid radius includes extra bias and offline-noise terms and can be larger
than the pure-online one, the accompanying
{\color{black}
geometric shrinkage can offset the larger radius when
the offline coverage and bias certificate are favorable,
}while the intersected design guarantees robustness against misleading offline data.

\section{Regret Analysis}\label{sec:regret_analysis}

This section provides regret guarantees for hybrid linear bandits with potential bias as well as the corresponding discussions. Theorem \ref{th1} first provides a regret upper bound of Algorithm \ref{alg:hybrid-linucb}.

{\color{black}
\paragraph{Rate notation for the upper bounds.}
In Theorem~\ref{th1} and Corollary~\ref{corollary1},
we treat $L,S,\lambda>0$ as fixed.
The notation $\widetilde{O}$ suppresses logarithmic
factors in $d,T,N$ and multiplicative constants depending
on $L,S,\lambda$.
This includes the dependence on $S$ arising from the
ridge contribution $\sqrt{\lambda}S$ in the confidence
radii, and factors arising from
$\max\{1,L^2/\lambda\}$ and $1+\lambda/L^2$
in the potential bounds.
For Corollary~\ref{corollary1}, the hidden constant may
additionally depend on the fixed parameter $c\in(0,1)$.
The dependence on $V$ and the offline spectral quantities
is retained in the displayed expressions.
}

\begin{theorem}\label{th1}
Following Algorithm \ref{alg:hybrid-linucb} with \textcolor{black}{confidence parameter
$\delta=\frac{1}{(1+2LS)(T+N+1)^2}$}, a valid bias bound $V$ and offline dataset $\{b_s,y_s\}_{s=1}^N$, the regret satisfies
\begin{equation*}{\label{eq:UB:occ1}}
\mathbb{E}\!\left[\text{Reg}(T) \mid {\{b_s\}_{s=1}^N}\right] \leq
\tilde{O} \left(
\min \!\left\{  d\sqrt{ T}, \alpha_1, \alpha_2 \right\} \right) ,
\end{equation*}
where
\begin{equation*}{\label{eq:alpha_1:occ2}}
\alpha_1=(\sqrt{\lambda_{\max}(\Sigma_0)}V+\sqrt{d})\sqrt{\frac{dT^2L^2}{TL^2+\lambda_{\min}(\Sigma_0)}},
\end{equation*}
\begin{equation*}{\label{eq:alpha_2:occ2}}
\begin{split}
\alpha_2
&=\Big(\sqrt{\lambda_{\max}(\Sigma_0)}\,V+\sqrt{d}\Big)
 \sqrt{\,T \sum_{k=1}^{d} m_k\,},\\
&m_k
=\min\Bigg\{
 \ln\!\Big(1+\frac{T L^2}{\lambda_k(\Sigma_0)}\Big),
 \; 1
\Bigg\}.
\end{split}
\end{equation*}
\end{theorem}

In the following, we discuss the main intuition and compare our results with related works.

\paragraph{Intuition of the regret.}
The upper bound highlights many key aspects.
\textcolor{black}{The term \(\sqrt{\lambda_{\max}(\Sigma_0)}V\) captures how offline bias can weaken the hybrid regret bound. Even when the bias certificate \(V\) is large, the minimum-of-two-UCB rule preserves the standard purely online regret guarantee.}

The result $\alpha_1$ explicit the core trade-off:
$\lambda_{\min}(\Sigma_0)$ quantifies the \emph{coverage} of offline data in different directions,
while $V$ captures its \emph{misalignment}.
Our regret bound precisely balances these two factors:
large coverage with small bias yields significant improvements;
large coverage with large bias prevents reliance on offline data;
and small coverage limits the overall impact of offline data.
In addition, the fractional form of $\alpha_1$ makes the benefit of offline data at large time horizons $T$ particularly transparent. Specifically, it clearly illustrates how the presence of offline data effectively reduces the dependence on $T$, i.e., how much exploration cost in terms of $T$ is saved due to the incorporation of offline data. This form also facilitates direct comparison with existing results that scale as $\widetilde{\mathcal{O}}(\sqrt{T})$, making it more convenient to compute and benchmark against prior regret bounds.

Meanwhile, $\alpha_2$ provides a more refined, dimension-wise interpretation of the role of offline data. It reveals how offline data reduces the effective exploration budget from the perspective of the ambient dimension. In particular, for each coordinate $k$, the contribution depends on the corresponding eigenvalue $\lambda_k(\Sigma_0)$ of the offline data Gram matrix. The larger this eigenvalue is, the greater the benefit brought by offline data along that direction. In the most favorable case, a sufficiently large eigenvalue essentially eliminates the need to explore that dimension, effectively reducing the problem dimension by one. Compared to $\alpha_1$, which only depends on the global quantity $\lambda_{\min}(\Sigma_0)$, $\alpha_2$ captures this effect in a more fine-grained, per-dimension manner.

{\color{black}
Finally, the relative size of the displayed rate expressions
$\alpha_1$ and $\alpha_2$ depends on the offline spectrum.
For isotropic offline Gram matrices, $\alpha_1\le\alpha_2$,
whereas $\alpha_2<\alpha_1$ can occur for anisotropic
spectra; see Appendix~\ref{app:comparsion of two UB}.
This comparison concerns the displayed expressions, with
the logarithmic prefactors in the regret bounds suppressed
consistently.
We therefore retain both expressions in Theorem~\ref{th1}.
}

\paragraph{Results in the reduced purely online setting or hybrid setting without bias.}
Intuitively, the first term in Theorem~\ref{th1} corresponds to the standard regret in the purely online setting, while the second term reflects the additional benefit obtained by leveraging hybrid feedback. When the offline dataset is empty, i.e., $\lambda_{\max}(\Sigma_0)=\lambda_{\min}(\Sigma_0)=0$, the second term coincides with the first, and our result recovers the regret bound of the classic LinUCB algorithm. Conversely, when the offline dataset is fully aligned with the online setting, i.e., $V=0$, the regret reduces to $\tilde{O}(d\sqrt{ T^2L^2/(TL^2 +\lambda_{\min}(\Sigma_0)) })$. This bound is strictly better than that of standard LinUCB whenever $\lambda_{\min}(\Sigma_0)>0$.

{\color{black}
To translate the empirical coverage in Theorem~1 into population
coverage, we use a standard covariance concentration result.
Suppose that $b_1,\ldots,b_N$ are sampled i.i.d.\ from
$\mathcal{D}$, and define
$\Sigma:=\mathbb{E}_{b\sim\mathcal{D}}[bb^\top],~
C_k:=\lambda_k(\Sigma),~
\Sigma_0:=\sum_{s=1}^N b_sb_s^\top.$
Lemma~3 in Appendix~E.4 shows that, for any $\eta\in(0,1)$,
with probability at least $1-\eta$,
$
\max_{k\in[d]}
\left|
\frac{\lambda_k(\Sigma_0)}{N}-C_k
\right|
\le
\varepsilon_N(\eta),~
\varepsilon_N(\eta)
:=
L^2\sqrt{\frac{8\log(2d/\eta)}{N}}.$
This concentration event allows us to replace the empirical spectral
quantities in Theorem~1 by their population counterparts.
}

\begin{corollary}\label{corollary1}
{\color{black}
Suppose that the offline actions $b_1,\ldots,b_N$ are sampled
i.i.d.\ from $\mathcal{D}$ and that
$
C_{\max}:=\max_{k\in[d]}C_k,~
C_{\min}:=\min_{k\in[d]}C_k>0.$
Fix $c\in(0,1)$ and run Algorithm~1 with
$\delta
=
\frac{1}{(1+2LS)(T+N+1)^2},$
as specified in Theorem~1. Set $\eta:=\delta$ and assume that
$\varepsilon_N(\eta)\le(1-c)C_{\min}.$
Then
}

\begin{equation*}{\label{eq:UB}}
\mathbb{E}_{b_s \sim \mathcal{D}}\!\left[\text{Reg}(T)\right] \leq
\tilde{O} \left(
\min \!\left\{  d\sqrt{ T}, \alpha_3, \alpha_4 \right\} \right) ,
\end{equation*}
where
\begin{equation*}{\label{eq:alpha_1:occ3}}
\alpha_3=(\sqrt{cNC_{\max}}V+\sqrt{d})\sqrt{\frac{dT^2L^2}{TL^2+cNC_{\min}}},
\end{equation*}
\begin{equation*}{\label{eq:alpha_2:occ3}}
\begin{split}
\alpha_4
&=\Big(\sqrt{cNC_{\max}}\,V+\sqrt{d}\Big)
 \sqrt{\,T \sum_{k=1}^{d} m_k'\,},\\
&m_k'
=\min\Bigg\{
 \ln\!\Big(1+\frac{T L^2}{cNC_k}\Big),
 \; 1
\Bigg\}.
\end{split}
\end{equation*}

{\color{black}
Here $\delta$ and $\eta$ control different events: $\delta$ is the
failure probability of the reward-noise confidence event, whereas
$\eta$ is the failure probability of the offline covariance
concentration event. We set them to the same numerical value only for
convenience. The condition
$\varepsilon_N(\eta)\le(1-c)C_{\min}$ ensures that, with probability
at least $1-\eta$,
$
\frac{\lambda_k(\Sigma_0)}{N}\ge cC_k,~k\in[d].$
With the explicit concentration radius above, a sufficient condition is
$N
\ge
\frac{8L^4}{(1-c)^2C_{\min}^2}
\log\left(
2d(1+2LS)(T+N+1)^2
\right).$
Thus, weaker population coverage requires more offline samples to
preserve a fixed fraction of that coverage empirically.}
\end{corollary}

\paragraph{Discussion of Corollary~\ref{corollary1}.}
Corollary~\ref{corollary1} makes explicit the interplay between the offline sample size $N$
and the online horizon $T$ in the resulting regret bound.
In contrast to Theorem~\ref{th1}, where the benefit of the offline data is encoded
implicitly through the empirical spectrum of $\Sigma_0$, the distribution-averaged
bound reveals a direct scaling in $N$ via the quantities $NC_k$.
The benefit is inherently dimension-dependent:
the gain along each direction $k$ is governed by the coverage strength
$C_k = \lambda_k(\Sigma)$ of the offline distribution.
Directions that are well-excited by the offline data (large $C_k$)
yield faster reduction in the corresponding logarithmic terms,
whereas poorly covered directions (small $C_k$) limit the achievable improvement.
This highlights that not only the quantity, but also the distributional
quality of the offline data determines the extent of regret reduction.

\paragraph{Comparison with \citet{DBLP:journals/corr/abs-2507-02762}. }
This work is the most closely related one that also investigates the hybrid linear bandit problem under potential bias. However, both its technical approach and its final results differ significantly from ours. Specifically, this work also constructs two confidence sets: one, as in our setting, based on the purely online dataset; the other, however, is not derived from the combined offline and online data but instead defined as an $\ell_2$-ball centered at $\theta^{\text{off}}$ with radius $V$. This construction does not effectively utilize the offline data, which is reflected in the regret bound by the absence of any improvement as the amount of offline data increases. Specifically, their regret order is $\tilde{O} (\min \{ {d\sqrt{T}, VT + \sqrt{d} T/\sqrt{\lambda_{\min}(\Sigma_0)}} \})$. When no offline data are available, the second term (intended to capture the effect of offline information) fails to recover the purely online result. When offline data are available and $V=0$, their result requires $\lambda_{\min}(\Sigma_0) > T/d$ in order to obtain any benefit. This contradicts the natural intuition that unbiased offline data should immediately enhance online learning performance. In contrast, our algorithm achieves such a benefit as soon as $\lambda_{\min}(\Sigma_0) > 0$, which is fully consistent with this intuition. Moreover, when $V \neq 0$, their bound suffers from a direct linear dependence on $VT$, while our result eliminates this dependence by more finely characterizing the influence of bias $V$ in terms of the quantity of offline data. Consequently, even when $V$ is large, our regret remains sub-linear in $T$ if the amount of offline data $\lambda_{\max}(\Sigma_0)$ is small, avoiding the overly pessimistic behavior exhibited in their bound.

\paragraph{Comparison with \citet{vijayan2025regret}.}

\citet{vijayan2025regret} study hybrid linear bandits in the \emph{unbiased} setting ($V=0$) and design an elimination-based algorithm.
Our approach targets a broader regime.
First, we allow an \emph{infinite} action set and do not require each offline sample to be collected independently, a fixed data-generating policy, or per-arm coverage conditions such as ensuring every arm in the support of $\pi_{\mathsf{off}}$ receives at least $\widetilde{\Omega}(\log((T+T_{\mathsf{off}})/d))$ samples.
In particular, their analysis critically relies on the assumption that offline samples are drawn \emph{i.i.d.} from a stationary policy.
This assumption is rather restrictive in practice: in many real-world scenarios, offline data are generated by adaptive or expert algorithms whose decisions evolve based on past feedback, violating independence.
Consequently, the framework of \citet{vijayan2025regret} cannot directly handle such correlated or adaptively collected offline datasets.
Our framework does not impose such independence assumptions, making it applicable to a much wider class of offline data sources, including those arising from adaptive or history-dependent policies.
Moreover, we analyze the \emph{biased} hybrid setting, which is both more general and technically more challenging. In the unbiased case, the two approaches achieve regret bounds of the same order.

\paragraph{Comparison with \citet{DBLP:conf/icml/CheungL24}. }
When our upper bound is reduced to the MAB setting, the key difference from the bound in \citet{DBLP:conf/icml/CheungL24} lies in the bias-related term.
Their bound involves a $VT$ term, whereas ours takes the form
$\tilde{O}(\sqrt{\tfrac{KN_{\max}}{T+N_{\min}}}\, VT)$
which is strictly tighter whenever $KN_{\max}-N_{\min}\le T$.
In the opposite regime, when the sample imbalance across arms is very large, our term can indeed be larger than theirs; yet it remains controlled by the magnitude of $V$, and never worse than the purely-online $\sqrt{T}$ dependence.
Thus, the more important message is that our bound makes the trade-off between $N$ (offline sample allocation) and $V$ (bias) transparent.

In the linear bandit setting, this intuition becomes even more pronounced.
A large $\lambda_{\max}(\Sigma_0)$ indicates that some directions are already well-explored by the offline data, but this also amplifies the effect of bias if it happens to concentrate along those directions.
Meanwhile, $\lambda_{\min}(\Sigma_0)$ provides a coverage guarantee across all directions; increasing it ensures more uniform exploration and consequently diminishes the adverse effect of bias as the geometry of the action space becomes better understood.
In this sense, our formulation highlights how the offline covariance structure governs the interplay between bias and online learning accuracy.

{\color{black}
\paragraph{Lower bound.}
Let $\lambda_i(\Sigma_0)$ and $q_i$ denote the eigenvalues and an orthonormal
eigenbasis of the prescribed offline Gram matrix $\Sigma_0$.
Let $v_i\ge 0$ be directional bias budgets satisfying
$\sum_{i=1}^d v_i^2\le V^2$, where $
    \bigl|q_i^\top(\theta_\star-\theta^{\mathrm{off}})\bigr|\le v_i.
$
To describe the action geometry, let $w_i\ge 0$ allocate the squared
action-norm budget across eigendirections, with
$\sum_{i=1}^d w_i\le 1$. Specifically, we consider
$    \mathcal A(w)
    :=
    \left\{
        a\in\mathbb R^d:
        |q_i^\top a|\le L\sqrt{w_i},\quad i\in[d]
    \right\}.$
Thus, $w_i$ determines how far actions can extend along $q_i$.
We call $w$ feasible if $N$ actions from $\mathcal A(w)$ can
realize the Gram matrix $\Sigma_0$.

\begin{theorem}[simplified lower bound]
\label{th2}
For every feasible $w$ satisfying the parameter-radius condition in Remark~\ref{Relation to the simplified main-text statement} of Appendix~\ref{Main lower bound}, there exists a fixed
offline action sequence $b_{1:N}\in\mathcal A(w)^N$ with Gram
matrix $\Sigma_0$ such that, for every non-anticipatory policy
$\pi$, there exists a Gaussian hybrid linear bandit instance
with action set $\mathcal A(w)$ and offline actions $b_{1:N}$,
satisfying the above directional bias budgets and the model's
parameter norm constraints, for which
\begin{equation*}
\label{eq:spectral-lower-bound}
    \mathbb E_\pi\!\left[\operatorname{Reg}(T)\mid b_{1:N}\right]
    \ge
    c_0 T\sum_{i=1}^d
    \min\left\{
        \frac{1}{\sqrt T},
        \;
        Lv_i\sqrt{w_i}
        +\frac{1}{\sqrt{T+\lambda_i(\Sigma_0)/(L^2w_i)}}
    \right\}.
\end{equation*}
Here $c_0>0$ is a universal constant, and the entire summand
is defined to be zero when $w_i=0$.
\end{theorem}

\paragraph{Intuition of the lower bound.}
Our upper and lower bounds both capture the benefit of offline
information and the limitation imposed by offline--online bias.
General tightness remains open.
Regarding $w_i$, holding $\lambda_i(\Sigma_0),v_i$ fixed, a larger action width both reduces effective offline coverage $\lambda_i(\Sigma_0)/(L^2w_i)$ and amplifies reward-scale bias, making the directional contribution nondecreasing.
Regarding $\lambda_i(\Sigma_0)$, stronger offline coverage reduces statistical
uncertainty when the action geometry is fixed.
However, for a fixed positive offline sample size $N$, feasibility
requires $w_i\ge\lambda_i(\Sigma_0)/(NL^2)$: a larger $\lambda_i(\Sigma_0)$ raises the
minimum action width needed along that eigendirection.
Accordingly, the reward-scale bias satisfies
$Lv_i\sqrt{w_i}\ge v_i\sqrt{\lambda_i(\Sigma_0)/N}$.
Thus, stronger coverage realized through wider action sets can
also amplify the effect of directional bias, linking the benefit
of offline information to the geometry-dependent cost of mismatch.
Regarding $v_i$, a larger budget permits greater offline--online discrepancy, producing reward ambiguity of scale $Lv_i\sqrt{w_i}$ that offline data alone cannot eliminate.
In the unbiased case, the bound has the same normalized spectral form as that of \citet{vijayan2025regret}; the feasibility and parameter-radius conditions are compared in Appendix~\ref{app:unbiased-comparison}.
}

\section{Experiments}\label{sec:exp}

\paragraph{Experimental setup.}
We conduct simulations in a fixed-action-set linear bandit setting. We sample
$\theta_*$ from a standard Gaussian distribution and normalize it to
$\|\theta_*\|_2=1$. We then sample $K$ actions in $\mathbb{R}^d$ and project
them into the unit ball so that $\|a\|_2\leq 1$ for all arms. Unless otherwise
specified, we use $d=5$, $T=20000$, noise standard deviation
$\sigma=0.1$, regularization parameter $\lambda=10^{-2}$, and confidence level
$\delta=0.01$.

We compare four methods: \textbf{H-LinUCB}, \textbf{Pure Online LinUCB},
\textbf{Warm-start LinUCB}, and \textbf{Offline-only Greedy}. H-LinUCB uses the
intersection of an online confidence set and a hybrid confidence set initialized
with biased offline data. Pure Online LinUCB ignores offline data and learns
only from online observations. Warm-start LinUCB uses all biased offline data to
initialize a standard LinUCB estimator and then continues online learning. This
baseline represents the naive strategy of treating biased offline data as if it
were unbiased. Offline-only Greedy uses only the biased offline data to estimate
the parameter and repeatedly plays the empirically best arm without online
updates.

To generate the biased offline dataset, we uniformly sample $N$ offline actions
from the fixed action set $\mathcal{A}$. The offline feedback is generated from
a biased parameter $    \theta^{\mathrm{off}}
    =
    \theta_* \pm \frac{V}{\sqrt d} u,$
where $u$ is a random unit vector and $V=\gamma\sqrt d$ is the bias bound used
by H-LinUCB. The online rewards are always generated from the true parameter
$\theta_*$.

We report cumulative pseudo-regret, $    \sum_{t=1}^T
    \left(
        \max_{a\in\mathcal{A}} a^\top \theta_*
        -
        a_t^\top \theta_*
    \right).$
Each experiment is repeated over $50$ independent runs. For a fixed problem
instance $(\theta_*,\mathcal{A})$, each run resamples the offline actions, the
bias direction, the bias sign, the offline noise, and the online reward noise.
All algorithms within the same run use the same online noise seed, and the
methods that use biased offline data are initialized from the same biased
offline dataset. We plot the mean cumulative regret and one-standard-error
bands over the $50$ runs. All methods are implemented in Python with NumPy using
Sherman--Morrison updates for matrix inverses.

\begin{figure}[t]
    \centering

    \begin{subfigure}[t]{0.325\linewidth}
        \centering
        \includegraphics[width=\linewidth]
        {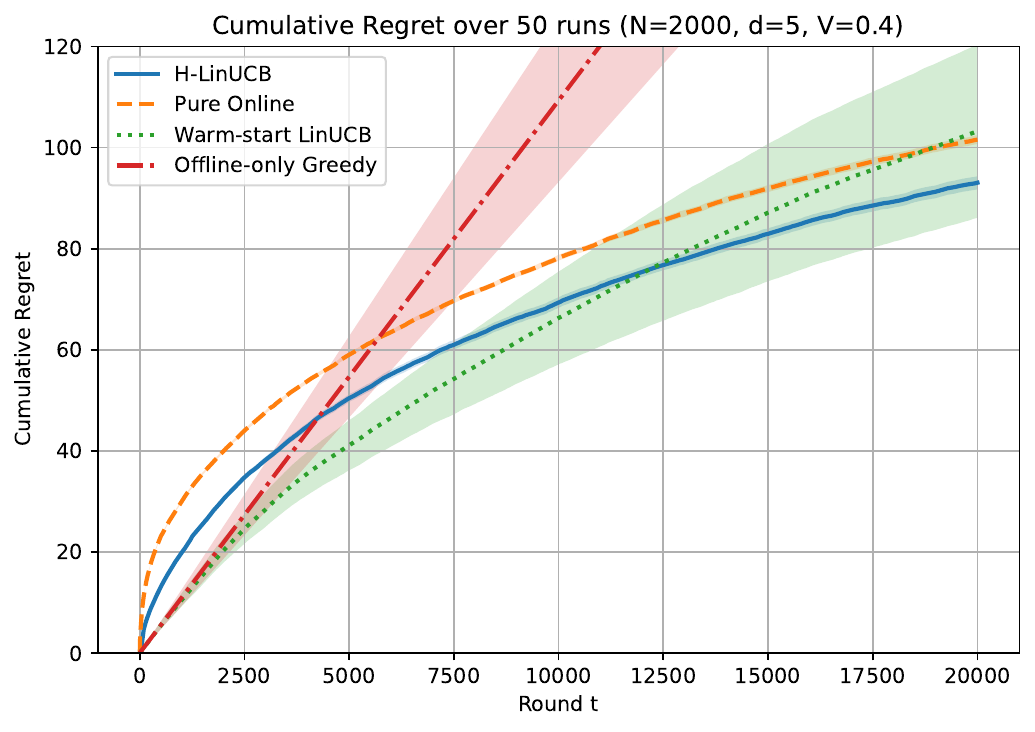}
        \caption{Cumulative regret over time.}
        \label{fig:main-regret}
    \end{subfigure}
    \hfill
    \begin{subfigure}[t]{0.325\linewidth}
        \centering
        \includegraphics[width=\linewidth]
        {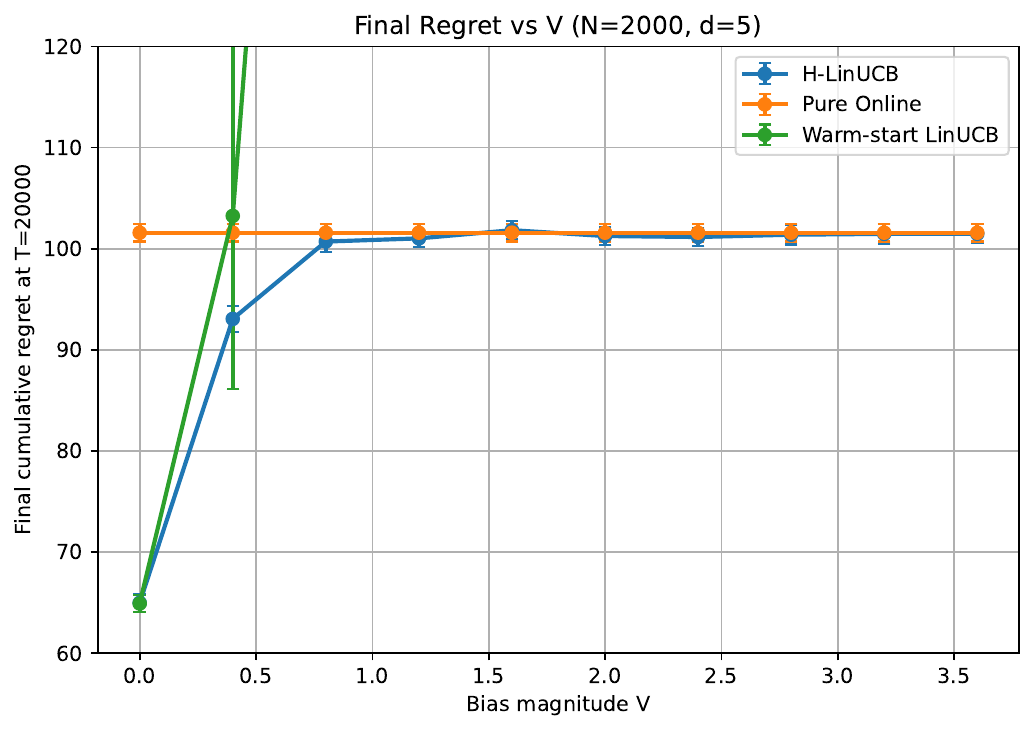}
        \caption{Effect of the bias magnitude $V$.}
        \label{fig:sweep-v}
    \end{subfigure}
    \hfill
    \begin{subfigure}[t]{0.325\linewidth}
        \centering
        \includegraphics[width=\linewidth]
        {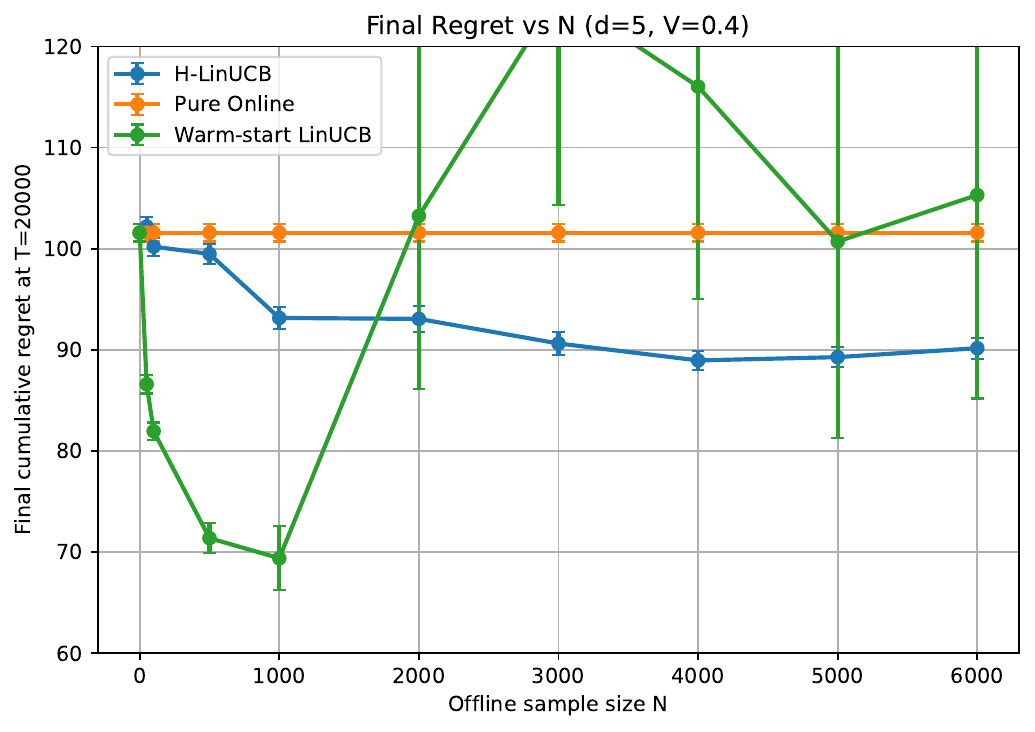}
        \caption{Effect of the offline sample size $N$.}
        \label{fig:sweep-n}
    \end{subfigure}

    \caption{
        Performance under biased offline data.
    }
    \label{fig:experiments}
\end{figure}

\paragraph{Experimental results.}
Figure~\ref{fig:main-regret} reports the cumulative regret curves of different algorithms.
We observe that offline-only greedy performs well only at the very beginning, but
its regret grows linearly because it never uses online feedback to correct the
biased offline estimate.
Warm-start LinUCB also benefits from the offline data
in an early phase and can even be the best method for a short period. However,
in the long run, it becomes worse than H-LinUCB and even worse than pure online
LinUCB. Moreover, warm-start LinUCB has a much larger variance: when the sampled
offline data happens to be less affected by the bias, it can perform well, but
when the offline data is biased in a misleading direction, the warm-start
estimator can lead to poor decisions.
In contrast, we observe that H-LinUCB achieves the best overall
performance. Even though the offline data is biased, H-LinUCB can still
effectively exploit it to accelerate online learning, while avoiding the
negative effect of the bias. This demonstrates the main advantage of our method:
it can benefit from offline data without fully trusting it as unbiased data.

Figure~\ref{fig:sweep-v} studies the effect of the bias magnitude $V$ with
$N=2000$ and $d=5$. When $V=0$, the offline data is essentially useful, and both
H-LinUCB and warm-start LinUCB can exploit it to improve over pure online
LinUCB. However, as soon as $V$ increases, warm-start LinUCB becomes much more
sensitive to the bias. For example, when $V$ increases from $0$ to $0.4$, its
average regret already becomes worse than pure online LinUCB, and its variance
also becomes very large. In comparison, H-LinUCB remains stable and still
achieves a clear advantage. As $V$ further increases, H-LinUCB becomes more
conservative, and its performance gradually approaches that of pure online
LinUCB, but it does not significantly degrade below the pure online baseline.
This confirms that the bias-aware confidence correction in H-LinUCB protects the
algorithm from overusing biased offline data.

Figure~\ref{fig:sweep-n} studies the effect of the offline sample size $N$ under
fixed $d=5$ and $V=0.4$. When $N$ is small, warm-start LinUCB can obtain a
noticeable benefit from the biased offline data. However, as $N$ increases, its
performance becomes increasingly unstable and eventually worse than both
H-LinUCB and pure online LinUCB. This is undesirable, because in offline-to-online
learning one would hope that more offline data should help rather than hurt.
The reason is that warm-start LinUCB treats biased offline data as unbiased; as
$N$ grows, the biased offline estimator dominates the online learning process.
In contrast, H-LinUCB shows the desired behavior: increasing $N$ allows it to
better balance the benefit of offline information and the risk of offline bias,
leading to improved performance. These results demonstrate that H-LinUCB can
safely leverage more offline data, whereas naive warm-starting may fail when
the biased offline data becomes too influential. We omit the offline-only greedy baseline from Figures~\ref{fig:sweep-v} and
\ref{fig:sweep-n} because its regret is much larger than the other methods and
is therefore significantly worse; including it would obscure the differences
among the remaining algorithms.

\section{Conclusion}\label{sec:conclusion}
{\color{black}
We propose Hybrid LinUCB for linear bandits with biased offline data.
Our regret bounds characterize the roles of offline coverage and bias
while preserving the standard online guarantee.
Future work includes geometry-adapted bias certificates, tighter regret
bounds, and extensions beyond linear models.
}

\subsection*{Acknowledgements}
The corresponding author Fang Kong is supported by National Natural Science Foundation of China (62506150) and Guangdong Basic and Applied Basic Research Foundation (2025A1515011412).

\newpage
\onecolumn
\appendix

\section*{Appendixes}
\appendix

\section{Related Work}\label{sec:related_work}

\paragraph{Online and Offline Linear Bandits.} The linear bandits problem is a generalization of the multi-armed bandit (MAB) setting, and has been widely studied due to its capacity to model many real-world applications. The online linear bandit problem dates back to \citet{DBLP:conf/colt/DaniHK08}, who extend Upper Confidence Bound (UCB) algorithms to the stochastic linear bandit setting. Later, \citet{DBLP:conf/nips/Abbasi-YadkoriPS11} develop the OFUL algorithm, achieving a regret upper bound of $\tilde{\mathcal{O}}(d\sqrt{T})$ for purely online regret minimization (without any offline data). Beyond UCB-type methods, \citet{DBLP:conf/icml/AgrawalG13} employ Thompson Sampling in linear contextual bandits.
Moreover, to address drawbacks of sub-optimal bounds in settings
with sub-exponential arm sets, a phased elimination algorithm
has been proposed \citep[see, e.g.,][]{lattimore2020bandit}.
In contrast, the offline linear bandits problem assumes that the agent has access to an offline dataset and aims to identify  the optimal action using that data. For example, \citet{DBLP:conf/nips/RashidinejadZMJ21} propose a pessimism-based algorithm for offline linear bandits and Markov decision processes. Similarly, \citet{DBLP:conf/nips/LiMS22} propose pessimistic learning rules for offline linear contextual bandits and prove the sub-optimality gap for fixed contexts.

\paragraph{Hybrid Bandits.} The hybrid bandits problem is closely related to the warm‐start bandits setting, which studies how to use offline data to accelerate online exploration. Several works address this in the MAB setting. \citet{shivaswamy2012multi} develop the HUCB algorithm, which exploits offline (historical) data to better approximate the confidence bounds in UCB‐style schemes.  \citet{DBLP:conf/icml/HaoJLRW23} propose a warm‐started Thompson Sampling approach that attains a Bayesian regret bound. However,  these works assume that the offline data and the online samples follow the same reward distribution—a strong assumption that often fails in practice. To relax this, \citet{DBLP:conf/icml/CheungL24} study a hybrid MAB problem in which the offline dataset may follow a different reward distribution than the online environment, and propose a MIN-UCB method that achieves a near-optimal regret bound given prior knowledge of the distribution shift.

As for the hybrid linear bandits problem,  most of existing works still focus on the unbiased reward distribution setting. \citet{DBLP:journals/kais/OetomoPBR23} extend ideas from hybrid MAB to linear contextual bandits by developing both Thompson Sampling– and LinUCB–based hybrid algorithms. \citet{vijayan2025regret} introduce an Offline-Online Phased Elimination (OOPE) algorithm for stochastic linear bandits. We notice this work has restrictive assumptions on the independence of offline data and finite arm set.

Methodologically, elimination in linear bandits typically hinges on (re-)designing a G-optimal allocation across phases: given a living action set, one selects a well-spread subset of actions to control the worst-case prediction variance.
After incorporating offline data, the design naturally adapts, but G-optimality optimizes only the \emph{geometry} of actions and does not directly encode the \emph{mismatch} between offline and online data; consequently, extending elimination cleanly from the unbiased to the biased case is nontrivial and, to our knowledge, remains open.
By contrast, our hybrid LinUCB constructs intersected confidence ellipsoids that explicitly capture the trade-off between bias and the size/structure of the offline data.
This yields a transparent, interpretable mechanism and, importantly, imposes no finiteness restriction on the action set—making the approach amenable to downstream RL formulations.

\theoremstyle{remark}
\newtheorem{remark}{Remark}

\begin{remark}
\citet{vijayan2025regret} also discuss the connection to the warm-start analysis of LinUCB.
By substituting $\Sigma_0 = T_{\mathsf{off}} V_{\pi_{\mathsf{off}}}$ into the framework of \citet{valko2014spectral} , one can recover regret bounds for LinUCB in the unbiased case.
If we reduce our setting to the unbiased case, their formulation again provides richer conclusions, as it quantifies the exploration reduction along each eigen-direction of $\Sigma_0$ rather than aggregating via $\lambda_{\min}(\Sigma_0)$.
This perspective might also inform some of the concerns and open problems we highlighted in the future work section.
\end{remark}

\begin{remark}
Moreover, we emphasize that the supposed advantage of elimination over LinUCB in terms of $d$ versus $\sqrt{d}$ dependence does not hold in general.
As rigorously discussed in Chapter~24 of the \citet{lattimore2020bandit}, the $\sqrt{d}$ rate is tied to the assumption of an infinite (or continuous) action set.
When the action set $\mathcal{A}$ is finite, say $\lvert \mathcal{A}\rvert = k$, the regret of LinUCB reduces from $\mathcal{O}(d\sqrt{T})$ to $\mathcal{O}(\sqrt{dT})$, eliminating the apparent gap.
\end{remark}

There are only few works focusing on hybrid linear bandits with biased reward distribution.
\citet{DBLP:journals/corr/abs-2507-02762} study a biased parametric model for dynamic pricing (a special case of linear bandits) and also discuss the broader linear bandit setting.
Their rate scales as $\tilde{O}\!\big(\sqrt{d}T/\sqrt{\lambda_{\min}(\Sigma_0)}\big)$ when $V=0$, which only improves upon the standard $O(d\sqrt{T})$ bound when $\lambda_{\min}(\Sigma_0)$ is sufficiently large; without such coverage, no uniform improvement is ensured.

\paragraph{Hybrid Reinforcement Learning.} The task of utilizing offline dataset to enhance the performance of online exploration has also been investigated broadly in the realm of Reinforcement Learning (RL) with the name of Hybrid RL. Most of existing works consider this  hybrid RL problem under the general function approximation setting. For instance, ~\citet{DBLP:conf/iclr/0001ZSBK023} propose hybrid Q-learning,  and~\citet{DBLP:conf/rlc/TanX24} develop a Global Optimism based on Local Fitting (GOLF)-based algorithm  with general Q-function approximation. We   point out that the general function approximation setting can recover the linear MDP setting~\citep{wagenmaker2023leveraging, DBLP:conf/nips/TanF024}. However, an assumption commonly used in these works is that the offline and online MDPs are the same—that is, they share the same transitions and reward functions—which may be overly restrictive for many real-world  RL applications. A recent work~\citep{DBLP:conf/aistats/QuSPYW25} addresses distribution shift in offline and online MDPs, terming this hybrid transfer RL. The authors propose the HySRL method to tackle this challenge. Nevertheless, this work only considers the tabular MDP without extending the proposed method to the general function approximation setting, and assume a known distribution shift lower bound between the offline and online environments.

\section{Proof sketch of theorem \ref{th1}}\label{sec:proof_sketch}
We outline the key steps of the regret analysis when the algorithm selects actions
based on the hybrid confidence ellipsoid. Detailed proofs are provided in Appendix~\ref{Appendix C}.

{\color{black}
\paragraph{Step 1: Regret decomposition.}
Work on the joint confidence event of Lemma~\ref{lemma1},
on which both the online and hybrid confidence sets contain
$\theta^\ast$ simultaneously over all rounds.
Since both UCBs upper-bound the true expected reward,
their minimum $U_t^{\mathrm{int}}$ does as well.
The action-selection rule in Algorithm~1 therefore gives
\[
\langle a^\ast,\theta^\ast\rangle
\le U_t^{\mathrm{int}}(a^\ast)
\le U_t^{\mathrm{int}}(a_t).
\]
Consequently,
\[
\begin{aligned}
r_t
&=
\langle a^\ast,\theta^\ast\rangle
-
\langle a_t,\theta^\ast\rangle
\\
&\le
U_t^{\mathrm{int}}(a_t)
-
\langle a_t,\theta^\ast\rangle
\\
&\le
2\min\left\{
\sqrt{\beta_t}\,\|a_t\|_{\Sigma_t^{-1}},
\sqrt{\beta_{t,N}}\,\|a_t\|_{\Sigma_{t,N}^{-1}}
\right\}.
\end{aligned}
\]
The last inequality bounds the estimation error and the UCB
bonus in each branch by the corresponding confidence width.
}

\paragraph{Step 2: Confidence sets.}
By Lemma~\ref{lemma1}, with high probability we have

\begingroup
\color{black}
\[
\|\hat\theta_t - \theta^\ast\|_{\Sigma_t} \le \sqrt{\beta_t},
\qquad
\|\hat\theta_{t,N} - \theta^\ast\|_{\Sigma_{t,N}} \le \sqrt{\beta_{t,N}}.
\]
\endgroup

\emph{Idea of Lemma~\ref{lemma1}.}
Start from
\begingroup
\color{black}
$\hat\theta_{t,N}-\theta^\ast
=\Sigma_{t,N}^{-1}\Big(\sum_{s=1}^{t-1} a_s x_s+\sum_{s=1}^{N} b_s y_s\Big)-\theta^\ast,$
\endgroup

and expand $x_s=\langle a_s,\theta^\ast\rangle+\eta_s$, $y_s=\langle b_s,\theta^{\rm off}\rangle+\eta'_s$ to obtain

\begingroup
\color{black}
\[
\begin{aligned}
\hat\theta_{t,N}-\theta^\ast
= \Sigma_{t,N}^{-1}\!\Big[
& \Sigma_0(\theta^{\rm off}-\theta^\ast)
+\sum_{s=1}^{t-1} a_s\eta_s  +\sum_{s=1}^{N} b_s\eta'_s
-\lambda\,\theta^\ast
\Big].
\end{aligned}
\]
\endgroup

Using $\|B^{-1}c\|_{B}=\|c\|_{B^{-1}}$ and the triangle inequality gives
\[
\|\hat\theta_{t,N}-\theta^\ast\|_{\Sigma_{\textcolor{black}{t},N}}
\le
\underbrace{\|\Sigma_0(\theta^{\mathrm{off}}-\theta^\ast)\|_{\Sigma_{\textcolor{black}{t},N}^{-1}}}_{\text{bias}}
+\underbrace{\Big\|\sum_{s=1}^{\textcolor{black}{t-1}} a_s\eta_s\Big\|_{\Sigma_{\textcolor{black}{t}}^{-1}}}_{\text{online noise}}
+\underbrace{\Big\|\sum_{s=1}^{N} b_s\eta'_s\Big\|_{\textcolor{black}{(\lambda I+\Sigma_0)}^{-1}}}_{\text{offline noise}}
+\underbrace{\sqrt{\lambda}\,\|\theta^\ast\|}_{\text{ridge}}.
\]

\begingroup
\color{black}
For the bias term, $\Sigma_{t,N}\succeq\lambda I+\Sigma_0$ implies
$\|\Sigma_0(\theta^{\rm off}-\theta^\ast)\|_{\Sigma_{t,N}^{-1}}
\le \sqrt{\lambda_{\max}(\Sigma_0)}\,\|\theta^{\rm off}-\theta^\ast\|
\le \sqrt{\lambda_{\max}(\Sigma_0)}\,V$.
\endgroup

For the two noise terms, apply self-normalized bounds (LinUCB/OFUL standard) to get

\begingroup
\color{black}
\begin{align*}
&\Big\|\sum_{s=1}^{t-1} a_s\eta_s\Big\|_{\Sigma_t^{-1}}
\le
\sqrt{2\log(\textcolor{black}{2}/\delta)+d\log\!\Big(1+\tfrac{tL^2}{d\lambda}\Big)},~\Big\|\sum_{s=1}^{N} b_s\eta'_s\Big\|_{(\lambda I+\Sigma_0)^{-1}}
\le
\sqrt{2\log(\textcolor{black}{2}/\delta)+d\log\!\Big(1+\tfrac{NL^2}{d\lambda}\Big)}.
\end{align*}
\endgroup

Combining the four pieces and using $\|\theta^\ast\|\le S$ yields
\begingroup
\color{black}
$\|\hat\theta_{t,N}-\theta^\ast\|_{\Sigma_{t,N}}
\le
\sqrt{\lambda_{\max}(\Sigma_0)}\,V+\sqrt{\beta_t}+\sqrt{\beta_N}$,
\endgroup
i.e., the stated hybrid radius.

\paragraph{Step 3: Controlling the hybrid norm.}
Here, $\alpha_2$ is inspired from Ch19 in bandits book \citep{lattimore2020bandit}, so the following steps are mainly introduce the part of bound $\alpha_1$.

\begingroup
\color{black}
The key quantity is $\|a_t\|_{\Sigma_{t,N}^{-1}}^2 = a_t^\top (\Sigma_t+\Sigma_0)^{-1} a_t $.
Using the matrix inversion identity
$A^{-1}-(A+B)^{-1} = A^{-1}B(A+B)^{-1}$ and eigen-decomposition, we obtain
\[
a_t^\top (\Sigma_t+\Sigma_0)^{-1} a_t
= \sum_{k=1}^d \frac{1}{1+\lambda_{k,t}} \gamma_{k,t}^2 ,
\]
where $\lambda_{k,t}$ are eigenvalues of $\Sigma_t^{-1/2} \Sigma_0 \Sigma_t^{-1/2}$
and $\gamma_{k,t}$ are corresponding coordinates.
\endgroup

\begingroup
\color{black}
Lemma~\ref{lemma2} and
$\lambda_{\max}(\Sigma_t)\le\lambda+(t-1)L^2$ give
\[
\lambda_{k,t}
\ge
\frac{\lambda_k(\Sigma_0)}{\lambda_{\max}(\Sigma_t)}
\ge
\frac{\lambda_k(\Sigma_0)}{\lambda+tL^2}.
\]
Hence,
\[
\frac{1}{1+\lambda_{k,t}}
\le
\frac{\lambda+tL^2}{\lambda+tL^2+\lambda_k(\Sigma_0)},
\]
showing that offline data regularizes the effective variance.
\endgroup

\begingroup
\color{black}
\paragraph{Step 4: Summation.}
The regularized elliptical-potential estimate in
Appendix~\ref{Appendix C} gives
\[
\sum_{t=1}^{T}\sum_{k=1}^{d}\gamma_{k,t}^2
=\sum_{t=1}^{T}a_t^\top\Sigma_t^{-1}a_t
=\widetilde{O}(d),
\]
where the hidden constant may depend on the fixed positive
parameters $\lambda$ and $L$.
Therefore,
\[
\begin{aligned}
\sum_{t=1}^{T}\|a_t\|_{\Sigma_{t,N}^{-1}}^2
&\le
\sum_{t=1}^{T}\sum_{k=1}^{d}
\frac{\lambda+tL^2}
{\lambda+tL^2+\lambda_k(\Sigma_0)}\gamma_{k,t}^2
\\
&\le
\frac{\lambda+TL^2}
{\lambda+TL^2+\lambda_{\min}(\Sigma_0)}
\sum_{t=1}^{T}\sum_{k=1}^{d}\gamma_{k,t}^2
\\
&=\widetilde{O}\left(
\frac{dTL^2}{TL^2+\lambda_{\min}(\Sigma_0)}
\right).
\end{aligned}
\]

\endgroup
\paragraph{Step 5: Aggregation.}
Applying Cauchy–Schwarz to the hybrid confidence-width bound gives
\begingroup
\color{black}
\[
\sum_{t=1}^{T}r_t
\le
2\sqrt{
T\beta_{T,N}
\sum_{t=1}^{T}a_t^\top\Sigma_{t,N}^{-1}a_t
}.
\]
\endgroup

\paragraph{Step 6: Final bound.}
Substituting the above estimates, together with $\alpha_2$ and using the regret analysis for pure online term gives the result.
    \begin{equation*}
    \mathbb{E}\!\left[\text{Reg}(T) \mid {\{b_s\}_{s=1}^N}\right] \le \tilde O\!\left(\min\{d\sqrt{T},\, \alpha_1,\, \alpha_2\}\right),
    \end{equation*}
    where
    \begin{equation*}{\label{eq:alpha_1}}
    \alpha_1=(\sqrt{\lambda_{\max}(\Sigma_0)}V+\sqrt{d})\sqrt{\frac{dT^2L^2}{TL^2+\lambda_{\min}(\Sigma_0)}},
    \end{equation*}
    \begin{equation*}{\label{eq:alpha_2}}
    \begin{split}
    \alpha_2
    &=\Big(\sqrt{\lambda_{\max}(\Sigma_0)}\,V+\sqrt{d}\Big)
     \sqrt{\,T \sum_{k=1}^{d} m_k\,},\\
    &m_k
    =\min\Bigg\{
     \ln\!\Big(1+\frac{T L^2}{\lambda_k(\Sigma_0)}\Big),
     \; 1
    \Bigg\},
    \end{split}
    \end{equation*}

\section{The Impossible Result}
\label{app:impossibility}

In this appendix, we show that the need for discrepancy information in our setting follows from the impossibility result for biased hybrid multi-armed bandits~\citep{DBLP:conf/icml/CheungL24}.

\newtheorem{proposition}{Proposition}

\begin{proposition}[Necessity of a discrepancy certificate]
Consider the biased hybrid linear bandit setting. Without any non-trivial upper bound on the discrepancy between the offline parameter $\theta^{\mathrm{off}}$ and the online parameter $\theta_*$, no algorithm can uniformly achieve the following two goals:
\begin{itemize}
\item it matches the regret guarantee of a pure-online linear bandit algorithm under arbitrary offline-online mismatch;
\item it improves over the pure-online baseline when the offline model is informative.
\end{itemize}
\end{proposition}

\begin{proof}
We prove the claim by reducing biased hybrid multi-armed bandits to a special case of biased hybrid linear bandits.

Consider an arbitrary $K$-armed stochastic bandit instance with online mean vector $\mu \in \mathbb{R}^K$ and offline mean vector $\mu^{\mathrm{off}} \in \mathbb{R}^K$. We construct a linear bandit instance with dimension $d=K$ and action set
\[
\mathcal{A}=\{e_1,\ldots,e_K\},
\]
where $e_i$ denotes the $i$-th canonical basis vector in $\mathbb{R}^K$. Let the online and offline linear parameters be
\[
\theta_*=\mu,
\qquad
\theta^{\mathrm{off}}=\mu^{\mathrm{off}}.
\]
Then selecting arm $i$ in the multi-armed bandit is equivalent to selecting action $e_i$ in the linear bandit. Indeed, the online expected reward of action $e_i$ is
\[
\mathbb{E}[r(e_i)]
=
\langle e_i,\theta_* \rangle
=
\theta_i
=
\mu_i,
\]
and the corresponding offline expected reward is
\[
\mathbb{E}[r^{\mathrm{off}}(e_i)]
=
\langle e_i,\theta^{\mathrm{off}}\rangle
=
\theta_i^{\mathrm{off}}
=
\mu_i^{\mathrm{off}}.
\]
Therefore, the biased hybrid multi-armed bandit problem is a special case of the biased hybrid linear bandit problem.

Suppose, for contradiction, that there exists a hybrid linear bandit algorithm that can safely exploit arbitrary offline data without any upper bound on $\|\theta^{\text{off}}-\theta_*\|_2$. In particular, suppose that this algorithm can match the pure-online regret guarantee under arbitrary offline-online mismatch and improve over the pure-online baseline whenever the offline model is informative. Applying this algorithm to the canonical-basis action set $\mathcal{A}={e_1,\ldots,e_K}$ would yield a non-anticipatory policy for biased hybrid multi-armed bandits with the same best-of-both-worlds property.

This contradicts the impossibility result of~\cite{DBLP:conf/icml/CheungL24}, which shows that offline data alone are insufficient to obtain such a guarantee without additional information controlling the offline-online bias. Hence, some auxiliary discrepancy information is necessary in our biased hybrid linear bandit setting.
\end{proof}

\section{Important Lemmas}
\begin{lemma}\label{lemma2}

\begingroup
\color{black}
For any symmetric positive definite matrix $A$ and
symmetric positive semidefinite matrix $B$, we have:
\endgroup

\begin{equation*}
    \lambda_{k}(A^{-1/2}BA^{-1/2})\ge\frac{\lambda_k(B)}{\lambda_{\max}(A)}
\end{equation*}
\end{lemma}

\subsection{Proof of lemma~\ref{lemma1}}\label{proof of lemma1}
\begin{proof}
Notice that:

\begingroup
\color{black}
\begin{align*}
\hat{\theta}_{t,N}-\theta_*
&=
\Sigma_{t,N}^{-1}
\left(
\sum_{s=1}^{t-1}a_sx_s
+\sum_{s=1}^{N}b_sy_s
\right)-\theta_*
\\
&=
\Sigma_{t,N}^{-1}
\left[
\Sigma_0(\theta^{\mathrm{off}}-\theta_*)
+\sum_{s=1}^{t-1}a_s\eta_s
+\sum_{s=1}^{N}b_s\eta'_s
-\lambda\theta_*
\right].
\end{align*}
\endgroup

Let $a,b\in\mathbb{R}^d$ be arbitrary vectors and let $B\in\mathbb{R}^{d\times d}$ be symmetric positive definite (SPD). If
$a=B^{-1}b,$~then

\begin{align*}
\|a\|_{B}^2
&:= a^\top B a
 = (B^{-1}b)^\top B (B^{-1}b)
 = b^\top B^{-1} b,\\
\Rightarrow\qquad
\|a\|_{B} &= \sqrt{\,b^\top B^{-1} b\,} \;=\; \|b\|_{B^{-1}}.
\end{align*}

\begingroup
\color{black}
Since $\Sigma_{t,N}\succeq\Sigma_t$ and
$\Sigma_{t,N}\succeq\lambda I+\Sigma_0$, the online and offline
noise terms can be bounded in the norms induced by
$\Sigma_t^{-1}$ and $(\lambda I+\Sigma_0)^{-1}$, respectively.
Moreover,
$\Sigma_0(\lambda I+\Sigma_0)^{-1}\Sigma_0\preceq\Sigma_0$,
so the bias bound remains valid even when $\Sigma_0$ is singular.

\endgroup
Then we have:

\begingroup
\color{black}
\begin{align*}
&\|\theta_* - \hat{\theta}_{t,N}\|_{\Sigma_{t,N}} \\
&= \Big\| \Sigma_0(\theta^{\mathrm{off}} - \theta_*)
   + \sum_{s=1}^{t-1} a_s \eta_s
   + \sum_{s=1}^N b_s \eta'_s -\lambda\theta_* \Big\|_{\Sigma_{t,N}^{-1}} \\[6pt]
& \le \|\Sigma_0 (\theta^{\mathrm{off}} - \theta_*)\|_{\Sigma_{t,N}^{-1}} + \Big\| \sum_{s=1}^{t-1} a_s \eta_s
   \Big\|_{\Sigma_{t,N}^{-1}}+ \Big\| \sum_{s=1}^N b_s \eta'_s \Big\|_{\Sigma_{t,N}^{-1}}+\sqrt{\lambda}S\\
& \le \|\Sigma_0 (\theta^{\mathrm{off}} - \theta_*)\|_{\Sigma_{t,N}^{-1}} + \Big\| \sum_{s=1}^{t-1} a_s \eta_s
   \Big\|_{\Sigma_{t}^{-1}}+ \Big\| \sum_{s=1}^N b_s \eta'_s \Big\|_{(\lambda I+\Sigma_0)^{-1}}+\sqrt{\lambda}S \\
& \le \|\Sigma_0 (\theta^{\mathrm{off}} - \theta_*)\|_{\Sigma_{t,N}^{-1}} + \sqrt{\,2 \log \!\left(\tfrac{\textcolor{black}{2}}{\delta}\right)
+ d\,\log \!\left( 1 + \tfrac{tL^2}{d\lambda} \right)}  \\
&~~~~~+\sqrt{\,2 \log \!\left(\tfrac{\textcolor{black}{2}}{\delta}\right)
+ d\,\log \!\left( 1 + \tfrac{NL^2}{d\lambda} \right)}  +\sqrt{\lambda}S  \\
&\leq \sqrt{\lambda_{\max}(\Sigma_0)} \cdot V +\sqrt{\beta_t} +\sqrt{\beta_N},
\end{align*}
\endgroup

{\color{black}
Fix the offline actions $b_1,\ldots,b_N$.
Apply Theorem~20.4 of~\cite{lattimore2020bandit}
to the online and offline noise terms with failure
probability $\delta/2$ each.
For the online process, the filtration includes the offline
data at initialization, and the concentration bound holds
simultaneously over all rounds.
By a union bound, both noise bounds hold on a common event
of conditional probability at least $1-\delta$.
On this event, the preceding decomposition yields the hybrid
confidence bound at every round.
The same online noise event also yields the online confidence
bound, so no additional failure probability is required.
Consequently,
\[
\Pr\!\left(
    \theta_*
    \in C_t^{\mathrm{on}} \cap C_t^{\mathrm{hyb}}
    \text{ for all } t=1,\ldots,T
    \,\middle|\, b_1,\ldots,b_N
\right)
\ge 1-\delta.
\]
}
\end{proof}

\subsection{Proof of lemma~\ref{lemma2}}

\begin{proof}
Let $U_k$ be a $k$-dimensional subspace spanned by the top-$k$ eigenvectors of $B$.
For any $u\in U_k$ with $u\neq 0$, we have the Rayleigh bound
\[
\frac{u^\top Bu}{\|u\|^2}\ \ge\ \lambda_k(B).
\]
Consider the $k$-dimensional subspace $S := A^{1/2}U_k$ and any $x\in S$ of the
form $x=A^{1/2}u$ with $u\in U_k$, $x\neq 0$. Then
\[
x^\top A^{-1/2}BA^{-1/2}x
= u^\top Bu
\ \ge\ \lambda_k(B)\,\|u\|^2.
\]
Moreover,
\[
\|x\|^2 = u^\top A u \ \le\ \lambda_{\max}(A)\,\|u\|^2
\quad\Rightarrow\quad
\|u\|^2 \ \ge\ \frac{\|x\|^2}{\lambda_{\max}(A)}.
\]
Hence for every nonzero $x\in S$,
\[
\frac{x^\top A^{-1/2}BA^{-1/2}x}{\|x\|^2}
\ \ge\ \frac{\lambda_k(B)}{\lambda_{\max}(A)}.
\]
Taking the minimum over unit vectors in $S$ and then the maximum over all
$k$-dimensional subspaces via the Courant--Fischer theorem yields
\begin{align*}
\lambda_k\!\big(A^{-1/2}BA^{-1/2}\big)
&=\max_{\dim S=k}\ \min_{\substack{x\in S\\ \|x\|=1}}
x^\top A^{-1/2}BA^{-1/2}x \\
\ &\ge\ \frac{\lambda_k(B)}{\lambda_{\max}(A)}.
\end{align*}
\end{proof}

\section{Proof of Theorem~\ref{th1}}\label{Appendix C}

{\color{black}
Fix the offline actions $b_1,\ldots,b_N$, and define
\[
\mathcal{G}
:=
\left\{
\theta_* \in C_t^{\mathrm{on}} \cap C_t^{\mathrm{hyb}}
\text{ for all } t=1,\ldots,T
\right\}.
\]
By Lemma~1,
\[
\Pr(\mathcal{G}^{c}\mid b_1,\ldots,b_N)\le\delta.
\]
The pathwise regret bounds in Sections~E.1 and~E.2
are derived on the event $\mathcal{G}$.
}

\subsection{Proof of $\alpha_1$}
\begin{proof}

{\color{black}
We first consider the unbiased case $V=0$.
The following optimism argument also applies when $V>0$,
using the confidence radii in Lemma~\ref{lemma1}.

For the selected action $a_t$, choose
\[
\begin{aligned}
\tilde{\theta}_t
&\in
\operatorname*{arg\,max}_{\theta\in C_t^{\mathrm{on}}}
\langle a_t,\theta\rangle,
\\
\tilde{\theta}_{t,N}
&\in
\operatorname*{arg\,max}_{\theta\in C_t^{\mathrm{hyb}}}
\langle a_t,\theta\rangle.
\end{aligned}
\]
By the support functions of the two confidence ellipsoids,
\[
\begin{aligned}
\langle a_t,\tilde{\theta}_t\rangle
&=
\langle a_t,\hat{\theta}_t\rangle
+
\sqrt{\beta_t}\,\|a_t\|_{\Sigma_t^{-1}},
\\
\langle a_t,\tilde{\theta}_{t,N}\rangle
&=
\langle a_t,\hat{\theta}_{t,N}\rangle
+
\sqrt{\beta_{t,N}}\,\|a_t\|_{\Sigma_{t,N}^{-1}}.
\end{aligned}
\]

On the joint confidence event $\mathcal{G}$, both confidence
sets contain $\theta_*$.
Using the definition of $U_t^{\mathrm{int}}$ and the
action-selection rule in Algorithm~1, we obtain
\[
\begin{aligned}
\langle a^*,\theta_*\rangle
&\le
U_t^{\mathrm{int}}(a^*)
\\
&\le
U_t^{\mathrm{int}}(a_t)
\\
&=
\min\left\{
\langle a_t,\tilde{\theta}_t\rangle,
\langle a_t,\tilde{\theta}_{t,N}\rangle
\right\}.
\end{aligned}
\]
Thus, the instantaneous regret is bounded by each of
$\langle a_t,\tilde{\theta}_t-\theta_*\rangle$
and
$\langle a_t,\tilde{\theta}_{t,N}-\theta_*\rangle$.
Applying Cauchy--Schwarz to the hybrid term gives
}

\begingroup
\color{black}
\begin{equation}\label{eq:r_t}
\begin{aligned}
r_t
&= \langle \theta_{*}, a^{*} \rangle
   - \langle \theta_{*}, a_t \rangle  \\
&\le
\langle \tilde{\theta}_{t,N} - \theta_{*}, a_t \rangle  \\
&\le
\|a_t\|_{\Sigma_{t,N}^{-1}}
\,
\|\tilde{\theta}_{t,N} - \theta_{*}\|_{\Sigma_{t,N}} .
\end{aligned}
\end{equation}
\endgroup

\begingroup
\color{black}
\[
\text{where}~~~\Sigma_{t,N}
=\lambda I
+\sum_{s=1}^{t-1}a_sa_s^\top
+\sum_{s=1}^{N}b_sb_s^\top
=\Sigma_t+\Sigma_0.
\]
\endgroup

\begingroup
\color{black}
{\color{black}
Since both $\widetilde{\theta}_{t,N}$ and $\theta_*$
belong to the hybrid confidence ellipsoid centered at
$\widehat{\theta}_{t,N}$, the triangle inequality gives
\[
\begin{aligned}
\|\widetilde{\theta}_{t,N}-\theta_*\|_{\Sigma_{t,N}}
&\le
\|\widetilde{\theta}_{t,N}
  -\widehat{\theta}_{t,N}\|_{\Sigma_{t,N}}
+
\|\widehat{\theta}_{t,N}
  -\theta_*\|_{\Sigma_{t,N}}
\\
&\le 2\sqrt{\beta_{t,N}}
\\
&=2(\sqrt{\beta_t}+\sqrt{\beta_N}).
\end{aligned}
\]}
\endgroup

\bigskip

\begingroup
\color{black}
\text{Further control $\|a_t\|_{\Sigma_{t,N}^{-1}}$:}
\endgroup

\text{We fix $t$, define }

\begingroup
\color{black}
\begin{align*}
\Delta_t( a_t ) &:= a_t^\top \Sigma_t ^{-1} a_t - a_t^\top (\Sigma_t+\Sigma_0)^{-1} a_t \\
&= a_t^\top \Sigma_t ^{-1} \Sigma_0 (\Sigma_t +\Sigma_0)^{-1} a_t.
\end{align*}
\endgroup

\text{From $A^{-1}-(A+B)^{-1} = A^{-1} B (A+B)^{-1}$}
(Matrix inversion identity)
\bigskip

\begingroup
\color{black}
\text{Let $C_t = \Sigma_t ^{-1/2} \Sigma_0 \Sigma_t ^{-1/2}$, and $y_t = \Sigma_t ^{-1/2} a_t$. Then }
\endgroup

\[
\Delta_t(a_t) = y_t^\top C_t (I+C_t)^{-1} y_t.
\]

\text{Consider spectral decomposition: $C_t = U_t \Lambda_t U_t^\top$. Let}
$z_t = U_t^\top y_t$, then
\[
\Delta_t(a_t) = z_t^\top \Lambda_t (I+\Lambda_t)^{-1} z_t.
\]

Since $U_t$ is orthogonal, $\|y_t\|=\|z_t\|$. Write $z_t=(\gamma_{1,t},\dots,\gamma_{d,t})^\top$,
then
\[
\Delta_t(a_t) = \sum_{k=1}^d \frac{\lambda_{k,t}}{1+\lambda_{k,t}} \gamma_{k,t}^2,
\]

where $\lambda_{k,t}$ is the k-th largest eigenvalue of $C_t$.

\text{And also $a_t^\top \Sigma_t^{-1} a_t = y_t^\top y_t = \|y_t\|^2 = \|z_t\|^2 = \sum_{k=1}^d \gamma_{k,t}^2$.}

\text{Then}

\begingroup
\color{black}
\begin{align*}
a_t^\top (\Sigma_t + \Sigma_0)^{-1} a_t
&= a_t^\top \Sigma_t^{-1} a_t - \Delta_t(a_t) \\
&= \sum_{k=1}^d \ \gamma_{k,t}^2
   - \sum_{k=1}^d \frac{\lambda_{k,t}}{1+\lambda_{k,t}} \gamma_{k,t}^2 \\
&= \sum_{k=1}^d \frac{1}{1+\lambda_{k,t}}\gamma_{k,t}^2.
\end{align*}
\endgroup

\bigskip

From Ch.19 lemma19.4 in bandits book \cite{lattimore2020bandit}:

\begingroup
\color{black}
Since $\Sigma_t\succeq\lambda I$, we have
$\|a_t\|_{\Sigma_t^{-1}}^2\le L^2/\lambda$.
The clipped elliptical-potential inequality therefore gives
\begin{align*}
\sum_{t=1}^{T}\|a_t\|_{\Sigma_t^{-1}}^2
&\le
\max\left\{1,\frac{L^2}{\lambda}\right\}
\sum_{t=1}^{T}
\min\left\{1,\|a_t\|_{\Sigma_t^{-1}}^2\right\}
\\
&\le
2\max\left\{1,\frac{L^2}{\lambda}\right\}
\log\frac{\det(\Sigma_{T+1})}{\det(\lambda I)}
\\
&\le
2\max\left\{1,\frac{L^2}{\lambda}\right\}
d\log\left(1+\frac{TL^2}{d\lambda}\right). \label{eq:O(d)}
\end{align*}
Consequently,

{\color{black}
\[
\begin{aligned}
\sum_{t=1}^{T}\sum_{k=1}^{d}\gamma_{k,t}^2
&=
\sum_{t=1}^{T}a_t^\top\Sigma_t^{-1}a_t
\\
&\le
2\max\left\{1,\frac{L^2}{\lambda}\right\}
d\log\left(1+\frac{TL^2}{d\lambda}\right).
\end{aligned}
\]
}

By Lemma~\ref{lemma2}, for every $t=1,\ldots,T$ and $k=1,\ldots,d$,
\[
\begin{aligned}
\lambda_{k,t}
&=\lambda_k\left(
\Sigma_t^{-1/2}\Sigma_0\Sigma_t^{-1/2}
\right)
\\
&\ge
\frac{\lambda_k(\Sigma_0)}{\lambda_{\max}(\Sigma_t)}
\ge
\frac{\lambda_k(\Sigma_0)}{\lambda+(t-1)L^2}
\ge
\frac{\lambda_k(\Sigma_0)}{\lambda+tL^2}.
\end{aligned}
\]
Define
\[
f(k,t)
=\frac{\lambda+tL^2}
{\lambda+tL^2+\lambda_k(\Sigma_0)},
\qquad
g(k,t)=\gamma_{k,t}^2.
\]
The spectral identity above implies
\[
\begin{aligned}
\sum_{t=1}^{T}\|a_t\|_{\Sigma_{t,N}^{-1}}^2
&=\sum_{t=1}^{T}\sum_{k=1}^{d}
\frac{\gamma_{k,t}^2}{1+\lambda_{k,t}}
\\
&\le
\sum_{t=1}^{T}\sum_{k=1}^{d}f(k,t)g(k,t).
\end{aligned}
\]
These bounds hold for all $\lambda_k(\Sigma_0)\ge0$.

Let $f_{\max}=\max_{t,k}f(k,t)$. Then
\[
\begin{aligned}
f_{\max}
&=\frac{\lambda+TL^2}
{\lambda+TL^2+\lambda_{\min}(\Sigma_0)}
\\
&\le
\left(1+\frac{\lambda}{L^2}\right)
\frac{TL^2}{TL^2+\lambda_{\min}(\Sigma_0)},
\end{aligned}
\]
where we used $T\ge1$ and $L>0$.

On the confidence event $\mathcal{G}$, the preceding regret
bound and Cauchy--Schwarz yield
\[
\begin{aligned}
\operatorname{Reg}(T)
&=\sum_{t=1}^{T}r_t
\\
&\le
2\sum_{t=1}^{T}\sqrt{\beta_{t,N}}\,
\|a_t\|_{\Sigma_{t,N}^{-1}}
\\
&\le
2\sqrt{T\beta_{T,N}}
\left(
\sum_{t=1}^{T}\|a_t\|_{\Sigma_{t,N}^{-1}}^2
\right)^{1/2}
\\
&\le
2\sqrt{T\beta_{T,N}}
\left(
f_{\max}\sum_{t=1}^{T}\sum_{k=1}^{d}g(k,t)
\right)^{1/2}
\\
&\textcolor{black}{
\le
\left[
8\max\left\{1,\frac{L^2}{\lambda}\right\}
dT\beta_{T,N}f_{\max}
\log\left(1+\frac{TL^2}{d\lambda}\right)
\right]^{1/2}
}
\\
&\textcolor{black}{
\le
\left[
8\max\left\{1,\frac{L^2}{\lambda}\right\}
\left(1+\frac{\lambda}{L^2}\right)
\beta_{T,N}
\frac{dT^2L^2}{TL^2+\lambda_{\min}(\Sigma_0)}
\log\left(1+\frac{TL^2}{d\lambda}\right)
\right]^{1/2}
}
\\
&=\widetilde{O}\left(
\sqrt{
\beta_{T,N}\frac{dT^2L^2}{TL^2+\lambda_{\min}(\Sigma_0)}
}
\right).
\end{aligned}
\]
Here $\lambda$ and $L$ are fixed positive parameters, and factors
depending only on them are absorbed into the hidden constant.
\endgroup

Now we only need to consider the pure online term and the case when $V \ne 0$:
\begin{align*}
\sum_t r_t
& \leq \sum_t \min \big\{ \|a_t\|_{\Sigma_t^{-1}} \|\theta^* - \textcolor{black}{\tilde{\theta}}_t\|_{\Sigma_t}, \; \|a_t\|_{\Sigma_{t,N}^{-1}} \|\theta^* - \textcolor{black}{\tilde{\theta}}_{t,N}\|_{\Sigma_{t,N}} \big\} \\[1ex]
&\leq \textcolor{black}{2} \sum_t \min \big\{ \|a_t\|_{\Sigma_t^{-1}} \cdot \sqrt{\beta_t}, \; \|a_t\|_{\Sigma_{t,N}^{-1}} \cdot \sqrt{\beta_{t,N}} \big\} \\[1ex]
&\textcolor{black}{
\le
\left[
8\max\left\{1,\frac{L^2}{\lambda}\right\}
dT\log\left(1+\frac{TL^2}{d\lambda}\right)
\right]^{1/2}
\min\left\{
\sqrt{\beta_T},
\sqrt{\beta_{T,N}f_{\max}}
\right\}
}
\\
&\leq \min~ \!\large\{ \tilde{O} \left( \sqrt{\beta_T d T} \right),\tilde{O} \left((\sqrt{\lambda_{\max}(\Sigma_0)}V+\sqrt{\beta_T}+\sqrt{\beta_N})\sqrt{\frac{dT^2L^2}{TL^2+\lambda_{\min}(\Sigma_0)}} \right) \large\} \\
\end{align*}

\end{proof}

\subsection{Proof of $\alpha_2$}

\begingroup
\color{black}
We apply the elliptical-potential inequality to the hybrid
design matrices, whose initial matrix is
$\Sigma_{1,N}=\lambda I+\Sigma_0$.
By Lemma~19.4 of~\cite{lattimore2020bandit},
\[
\begin{aligned}
\sum_{t=1}^{T}
\min\left\{1,\|a_t\|_{\Sigma_{t,N}^{-1}}^2\right\}
&\le
2\ln\frac{\det(\Sigma_{T+1,N})}{\det(\lambda I+\Sigma_0)}
\\
&\le
2\sum_{k=1}^{d}
\ln\left(
\frac{\lambda+\lambda_k(\Sigma_0)+TL^2}
{\lambda+\lambda_k(\Sigma_0)}
\right)
\\
&=
2\sum_{k=1}^{d}
\ln\left(
1+\frac{TL^2}{\lambda+\lambda_k(\Sigma_0)}
\right).
\end{aligned}
\]
The second inequality follows from
\[
\Sigma_{T+1,N}
=\lambda I+\Sigma_0+\sum_{t=1}^{T}a_ta_t^\top
\preceq\lambda I+\Sigma_0+TL^2I.
\]

\endgroup

\begingroup
\color{black}
To connect the regularized potential bound to the spectral terms
in Theorem~\ref{th1}, recall
\[
m_k=\min\left\{
\log\left(1+\frac{TL^2}{\lambda_k(\Sigma_0)}\right),1
\right\},
\]
with $m_k=1$ when $\lambda_k(\Sigma_0)=0$.
For every $k$,
\[
\log\left(1+\frac{TL^2}{\lambda+\lambda_k(\Sigma_0)}\right)
\le
\max\left\{1,\log\left(1+\frac{TL^2}{\lambda}\right)\right\}m_k.
\]
For $\lambda_k(\Sigma_0)>0$, if
$\log(1+TL^2/\lambda_k(\Sigma_0))\le1$,
the left-hand side is at most $m_k$.
Otherwise $m_k=1$, and the left-hand side is at most
$\log(1+TL^2/\lambda)$.
The latter argument also applies when $\lambda_k(\Sigma_0)=0$.

Since $\Sigma_{t,N}\succeq\lambda I$, we have
$\|a_t\|_{\Sigma_{t,N}^{-1}}^2\le L^2/\lambda$.
Combining this observation with the potential bound above gives
\[
\begin{aligned}
\sum_{t=1}^{T}\|a_t\|_{\Sigma_{t,N}^{-1}}^2
&\le
\max\left\{1,\frac{L^2}{\lambda}\right\}
\sum_{t=1}^{T}\min\left\{1,\|a_t\|_{\Sigma_{t,N}^{-1}}^2\right\}
\\
&\le
2\max\left\{1,\frac{L^2}{\lambda}\right\}
\max\left\{1,\log\left(1+\frac{TL^2}{\lambda}\right)\right\}
\sum_{k=1}^{d}m_k.
\end{aligned}
\]
On the confidence event $\mathcal{G}$, optimism and
Cauchy--Schwarz therefore imply
\[
\begin{aligned}
\operatorname{Reg}(T)
&=\sum_{t=1}^{T}r_t
\\
&\le
2\sum_{t=1}^{T}\sqrt{\beta_{t,N}}\,
\|a_t\|_{\Sigma_{t,N}^{-1}}
\\
&\le
2\sqrt{T\beta_{T,N}}
\left(\sum_{t=1}^{T}\|a_t\|_{\Sigma_{t,N}^{-1}}^2\right)^{1/2}
\\
&\le
\left[
8T\beta_{T,N}
\max\left\{1,\frac{L^2}{\lambda}\right\}
\max\left\{1,\log\left(1+\frac{TL^2}{\lambda}\right)\right\}
\sum_{k=1}^{d}m_k
\right]^{1/2}
\\
&=\widetilde{O}\left(
\left(\sqrt{\lambda_{\max}(\Sigma_0)}\,V+\sqrt{d}\right)
\sqrt{T\sum_{k=1}^{d}m_k}
\right).
\end{aligned}
\]
Here $L,S$, and $\lambda>0$ are fixed parameters and the
confidence parameter is chosen as in Theorem~\ref{th1}.
The additional factor
$\max\{1,\log(1+TL^2/\lambda)\}$ is logarithmic in $T$,
and $\max\{1,L^2/\lambda\}$ is a fixed constant.
They are absorbed into the $\widetilde{O}$ notation, preserving
the stated expression for $\alpha_2$.

\endgroup

{\color{black}
We now convert the pathwise bounds into an expected
regret bound.
Let $B_T(\delta;b_1,\ldots,b_N)$ denote the deterministic
upper bound on $R_T$ obtained on $\mathcal{G}$ by combining
the online bound and the bounds in Sections~E.1 and~E.2.
Since $\|a\|\le L$ for every $a\in\mathcal{A}$ and
$\|\theta_*\|\le S$, we have
\[
0\le r_t
=\langle a^*-a_t,\theta_*\rangle
\le 2LS,
\qquad
0\le R_T\le 2LST.
\]
Therefore,
\begin{align*}
\mathbb{E}[R_T\mid b_1,\ldots,b_N]
&=
\mathbb{E}[R_T\mathbf{1}_{\mathcal{G}}
           \mid b_1,\ldots,b_N]
+
\mathbb{E}[R_T\mathbf{1}_{\mathcal{G}^{c}}
           \mid b_1,\ldots,b_N]
\\
&\le
B_T(\delta;b_1,\ldots,b_N)
+
2LST\,\Pr(\mathcal{G}^{c}\mid b_1,\ldots,b_N)
\\
&\le
B_T(\delta;b_1,\ldots,b_N)+2LST\delta.
\end{align*}
For the confidence parameter specified in Theorem~\ref{th1},
\[
2LST\delta
\le \frac{T}{(T+N+1)^2}
\le \frac{dT}{\sqrt{T+N}}
\le \min\{d\sqrt{T},\alpha_1,\alpha_2\}.
\]
Here the last inequality follows from
$\lambda_k(\Sigma_0)\le NL^2$ and
$\log(1+x)\ge x/(1+x)$ for $x\ge0$.
Moreover,
\[
\log(1/\delta)
=
\log(1+2LS)+2\log(T+N+1),
\]
so this choice introduces only logarithmic dependence
on $T$ and $N$ into the confidence radii.
Thus the failure-event contribution is absorbed into
the stated $\widetilde{O}$ bound.

}

\subsection{Comparison of two bounds}\label{app:comparsion of two UB}

{\color{black}
We compare the displayed rate expressions $\alpha_1$ and
$\alpha_2$ in Theorem~\ref{th1}, retaining the clipping in
\[
m_k
=
\min\left\{
\ln\left(1+\frac{TL^2}{\lambda_k(\Sigma_0)}\right),
1
\right\}.
\]
The logarithmic prefactors suppressed by the
$\widetilde{O}$ notation are consistently excluded from
this comparison.

First, consider an isotropic offline Gram matrix
$\Sigma_0=sI$ with $s>0$, and set $x=TL^2/s$.
The common factor
$\sqrt{\lambda_{\max}(\Sigma_0)}V+\sqrt{d}$
cancels when comparing the two expressions, giving
\[
\frac{\alpha_1^2}{\alpha_2^2}
=
\frac{x/(1+x)}
{\min\{\ln(1+x),1\}}
\le 1.
\]
Indeed, $\ln(1+x)\ge x/(1+x)$ and
$1\ge x/(1+x)$ for every $x\ge0$.
Thus, $\alpha_1\le\alpha_2$ throughout the isotropic case;
there is no crossover as $x$ varies.
When $s=0$, the convention $m_k=1$ gives
$\alpha_1=\alpha_2=d\sqrt{T}$.

For an anisotropic spectrum, the reverse ordering can
occur. For example, take $d=2$ and
\[
\Sigma_0=TL^2\operatorname{diag}(4,1).
\]
This Gram matrix can be realized by $4T$ offline actions
equal to $Le_1$ and $T$ offline actions equal to $Le_2$,
where $e_1,e_2$ are the standard basis vectors.
Here,
\[
m_1=\ln(5/4),
\qquad
m_2=\ln 2,
\]
and neither term is affected by clipping.
Consequently,
\[
\frac{\alpha_2^2}{\alpha_1^2}
=
\frac{T\{\ln(5/4)+\ln 2\}}
     {2T^2L^2/(TL^2+TL^2)}
=
\ln(5/2)
<1.
\]
Hence $\alpha_2<\alpha_1$ in this example.

These comparisons show that neither displayed expression
dominates the other over all offline spectra.
The ordering concerns $\alpha_1$ and $\alpha_2$ as defined
in Theorem~\ref{th1}; comparing the fully explicit
finite-time bounds additionally requires the logarithmic
and regularization-dependent factors retained in
Appendices~E.1 and~E.2.
}

\subsection{Proof of Corollary~\ref{corollary1}}
\begin{lemma}[Lower bound on all eigenvalues of $\Sigma_0$ via distributional coverage]
\label{lem:eig-lb}
Let $b_1,\dots,b_N \stackrel{\mathrm{i.i.d.}}{\sim}\mathcal D \subset \mathbb R^d$ and assume
$\|b\|_2 \le L$ almost surely. Define
\[
\Sigma_0 := \sum_{s=1}^N b_s b_s^\top,
\qquad
\Sigma := \mathbb E[bb^\top],
\qquad
C_k := \lambda_k(\Sigma)\ (k\in[d]).
\]
Then for any $\delta\in(0,1)$, with probability at least $1-\delta$,
{\color{black}
\[
\left\|\frac{1}{N}\Sigma_0-\Sigma\right\|
\le
\varepsilon_N(\delta)
:=
L^2\sqrt{\frac{8\log(2d/\delta)}{N}}.
\]
}
and consequently, simultaneously for all $k\in[d]$,
\[
\lambda_k(\Sigma_0) \ge N\bigl(C_k - \varepsilon_N(\delta)\bigr).
\]
In particular, if $\varepsilon_N(\delta)\le (1-c) \min_{k\in[d]} C_k,~\forall c \in (0,1)$, then
\[
\lambda_k(\Sigma_0) \ge c\, N C_k,
\qquad \forall k\in[d].
\]
\end{lemma}

\begin{proof}
Write
\[
\frac{1}{N}\Sigma_0 - \Sigma
=
\frac{1}{N}\sum_{s=1}^N \Bigl(b_s b_s^\top - \Sigma\Bigr)
=: \frac{1}{N}\sum_{s=1}^N X_s,
\]
where $\{X_s\}$ are i.i.d.\ random symmetric matrices with $\mathbb E[X_s]=0$.
{\color{black}
Since $0\preceq b_sb_s^\top\preceq L^2I$ and
$0\preceq\Sigma\preceq L^2I$, we have
$-L^2I\preceq X_s\preceq L^2I$, and hence
$X_s^2\preceq L^4I$.
Applying the matrix Hoeffding inequality to both
$\{X_s\}$ and $\{-X_s\}$ gives, for every $u>0$,
\[
\Pr\!\left(
\left\|\frac{1}{N}\sum_{s=1}^N X_s\right\|
\ge u
\right)
\le
2d\exp\!\left(-\frac{Nu^2}{8L^4}\right).
\]
Taking $u=\varepsilon_N(\delta)$ gives the stated
concentration bound with failure probability at most
$\delta$.
}

On this event, we use Weyl's eigenvalue perturbation inequality: for any two symmetric matrices
$A,B$ and any $k\in[d]$,
\[
|\lambda_k(A)-\lambda_k(B)| \le \|A-B\|.
\]
Taking $A=\frac{1}{N}\Sigma_0$ and $B=\Sigma$ gives, simultaneously for all $k$,
\[
\lambda_k\!\left(\frac{1}{N}\Sigma_0\right)
\ge
\lambda_k(\Sigma) - \left\|\frac{1}{N}\Sigma_0 - \Sigma\right\|
\ge
C_k - \varepsilon_N(\delta).
\]
Multiplying both sides by $N$ yields
$\lambda_k(\Sigma_0)\ge N(C_k-\varepsilon_N(\delta))$ for all $k$.
If moreover $\varepsilon_N(\delta)\le (1-c)\min_k C_k$, then
$\lambda_k(\Sigma_0)\ge c N C_k$ for all $k$.
\end{proof}

\begin{proof}[Proof of Corollary 1]

{\color{black}
Let
\[
\mathcal{E}:=
\left\{
\left\|\frac{1}{N}\Sigma_0-\Sigma\right\|_{\mathrm{op}}
\le \varepsilon_N(\eta)
\right\},
\]
where $\eta$ is specified in Corollary~1.
By Lemma~3,
\[
\Pr_{b_{1:N}}(\mathcal{E}^{c})\le\eta.
\]
Under the assumption
$\varepsilon_N(\eta)\le(1-c)C_{\min}$,
the event $\mathcal{E}$ implies
\[
\lambda_k(\Sigma_0)\ge cNC_k,
\qquad k=1,\ldots,d.
\]

}

\medskip

\noindent
\textbf{Step 1: Bounding the conditional regret on $\mathcal E$.}

Under event $\mathcal E$, we have

\[
\lambda_{\min}(\Sigma_0) \ge c N C_{\min},
\qquad
\lambda_k(\Sigma_0) \ge c N C_k.
\]

Since $x\mapsto \ln(1 + TL^2/x)$ is decreasing in $x$,
it follows that

\[
m_k
=
\min\left\{
\ln\!\left(1 + \frac{TL^2}{\lambda_k(\Sigma_0)}\right), 1
\right\}
\le
\min\left\{
\ln\!\left(1 + \frac{TL^2}{cNC_k}\right), 1
\right\}
=: m_k'.
\]

Similarly,

\[
\frac{1}{TL^2 + \lambda_{\min}(\Sigma_0)}
\le
\frac{1}{TL^2 + c NC_{\min}}.
\]

{\color{black}
We also need an upper bound for the bias-dependent
numerator. On the same event $\mathcal{E}$,
\[
\begin{aligned}
\lambda_{\max}(\Sigma_0)
&\le
N\bigl(C_{\max}+\varepsilon_N(\eta)\bigr)
\\
&\le
N\bigl(C_{\max}+(1-c)C_{\min}\bigr)
\\
&\le
(2-c)NC_{\max}.
\end{aligned}
\]
Here the first inequality follows from
$\|N^{-1}\Sigma_0-\Sigma\|_{\mathrm{op}}
\le\varepsilon_N(\eta)$, and the remaining inequalities
use the coverage condition and $C_{\min}\le C_{\max}$.

Consequently,
\[
\begin{aligned}
\sqrt{\lambda_{\max}(\Sigma_0)}\,V+\sqrt{d}
&\le
\sqrt{(2-c)NC_{\max}}\,V+\sqrt{d}
\\
&\le
\sqrt{\frac{2-c}{c}}\,
\left(\sqrt{cNC_{\max}}\,V+\sqrt{d}\right).
\end{aligned}
\]
Combining this inequality with the preceding bounds on
$m_k$ and $1/(TL^2+\lambda_{\min}(\Sigma_0))$ gives
\[
\alpha_1
\le
\sqrt{\frac{2-c}{c}}\,\alpha_3,
\qquad
\alpha_2
\le
\sqrt{\frac{2-c}{c}}\,\alpha_4,
\]
where $\alpha_3,\alpha_4$ are defined in Corollary~1.
Since $c\in(0,1)$ is fixed, the factor
$\sqrt{(2-c)/c}$ can be absorbed into the hidden constant.
Theorem~1 therefore yields, on $\mathcal{E}$,
\[
\mathbb{E}[\mathrm{Reg}(T)\mid b_{1:N}]
\le
\widetilde{O}\!\left(
\min\{d\sqrt{T},\alpha_3,\alpha_4\}
\right).
\]
}

\medskip

\noindent

{\color{black}
\paragraph{Step 2: Taking expectation over the offline actions.}
Define
\[
g(b_{1:N})
:=
\mathbb{E}[R_T\mid b_{1:N}],
\]
where the conditional expectation includes the offline
and online reward noise and any algorithmic randomization.
Since $0\le R_T\le 2LST$, we also have
$0\le g(b_{1:N})\le 2LST$.

By the tower property and the bound from Step~1,
\begin{align*}
\mathbb{E}[R_T]
&=
\mathbb{E}_{b_{1:N}}[g(b_{1:N})]
\\
&=
\mathbb{E}_{b_{1:N}}
[g(b_{1:N})\mathbf{1}_{\mathcal{E}}]
+
\mathbb{E}_{b_{1:N}}
[g(b_{1:N})\mathbf{1}_{\mathcal{E}^{c}}]
\\
&\le
\widetilde{O}\!\left(
\min\{d\sqrt{T},\alpha_3,\alpha_4\}
\right)
+
2LST\,\Pr_{b_{1:N}}(\mathcal{E}^{c})
\\
&\le
\widetilde{O}\!\left(
\min\{d\sqrt{T},\alpha_3,\alpha_4\}
\right)
+
2LST\eta.
\end{align*}
The contribution from failures of the noise confidence
event has already been accounted for in Theorem~1.

To control the remaining term uniformly in $N$, note that
$C_k\le L^2$ for every $k$.
Together with $0<c<1$ and
$\log(1+x)\ge x/(1+x)$ for $x\ge0$, this gives
\[
m'_k
=
\min\left\{
\log\left(1+\frac{TL^2}{cNC_k}\right),1
\right\}
\ge \frac{T}{T+N}.
\]
Consequently, the definitions of $\alpha_3$ and $\alpha_4$
imply
\[
\min\{d\sqrt{T},\alpha_3,\alpha_4\}
\ge \frac{dT}{\sqrt{T+N}}.
\]
For the specified choice of $\eta$, we therefore have
\[
2LST\eta
\le \frac{T}{(T+N+1)^2}
\le \frac{dT}{\sqrt{T+N}}
\le \min\{d\sqrt{T},\alpha_3,\alpha_4\}.
\]
Thus the remaining failure-event contribution is absorbed
into the stated bound, yielding
\[
\mathbb{E}[R_T]
\le
\widetilde{O}\!\left(
\min\{d\sqrt{T},\alpha_3,\alpha_4\}
\right).
\]
This completes the proof.}

\end{proof}

{\color{black}
\section{Proof of Theorem~\ref{th2} and Comparison}\label{Appendix D}
\subsection{Problem Class and Notation}
\label{subsec:lb-problem-class}

Fix the dimension $d$, online horizon $T$, offline sample size $N$,
action norm bound $L$, parameter norm bound $S$, and global bias
certificate $V$. Write $[d]:=\{1,\ldots,d\}$.

\paragraph{Target offline spectrum.}
Let $\lambda_1(\Sigma_0)\ge\lambda_2(\Sigma_0)\ge\cdots\ge\lambda_d(\Sigma_0)\ge0$ be the target
offline spectrum.
For an orthogonal matrix
$Q:=[q_1,\ldots,q_d]\in\mathbb R^{d\times d}$, we construct fixed
offline actions $b_1,\ldots,b_N$ whose Gram matrix satisfies
\[
    \Sigma_0:=\sum_{s=1}^N b_sb_s^\top
    =Q\operatorname{diag}(\lambda_1(\Sigma_0),\ldots,\lambda_d(\Sigma_0))Q^\top.
\]
Thus $q_i^\top q_j=\mathbf 1\{i=j\}$ and
$\Sigma_0q_i=\lambda_i(\Sigma_0)q_i$: $\lambda_i(\Sigma_0)$ measures offline Gram
information along eigendirection $q_i$.

\paragraph{Directional bias budgets.}
Let $v=(v_1,\ldots,v_d)\in\mathbb R_+^d$ satisfy
$\sum_{i=1}^d v_i^2\le V^2$. The hard instances will satisfy
\[
    \left|q_i^\top(\theta^\star-\theta^{\mathrm{off}})\right|
    \le v_i,\qquad i\in[d],
\]
so $v_i$ is a bias budget along $q_i$. By Parseval's identity,
\[
    \|\theta^\star-\theta^{\mathrm{off}}\|_2^2
    =\sum_{i=1}^d
      \left(q_i^\top(\theta^\star-\theta^{\mathrm{off}})\right)^2
    \le\sum_{i=1}^d v_i^2\le V^2.
\]
Hence $\|\theta^\star-\theta^{\mathrm{off}}\|_2\le\|v\|_2\le V$,
and these directional constraints define a valid subclass of the
original problem class.

\paragraph{Working in the eigenbasis.}
The common rotation $\widetilde a=Q^\top a$,
$\widetilde b_s=Q^\top b_s$, and
$\widetilde\theta=Q^\top\theta$ preserves norms and inner products:
$\|\widetilde a\|_2=\|a\|_2$,
$\|\widetilde b_s\|_2=\|b_s\|_2$, and
$\langle a,\theta\rangle=\langle\widetilde a,\widetilde\theta\rangle$.
Moreover,
\[
    \sum_{s=1}^N\widetilde b_s\widetilde b_s^\top
    =Q^\top\Sigma_0Q
    =\operatorname{diag}(\lambda_1(\Sigma_0),\ldots,\lambda_d(\Sigma_0)).
\]
We therefore work without loss of generality in this eigenbasis,
taking $q_i=e_i$ and
$\Sigma_0=\operatorname{diag}(\lambda_1(\Sigma_0),\ldots,\lambda_d(\Sigma_0))$.
All subsequent coordinates refer to this basis.

\paragraph{Spectrum-adapted action geometry.}
For $w=(w_1,\ldots,w_d)\in\mathbb R_+^d$ with
$\sum_{i=1}^d w_i\le1$, define the directional half-widths
$c_i:=L\sqrt{w_i}$, $i\in[d]$, and the hyper-rectangular action set
\[
    \mathcal A(w):=
    \{a\in\mathbb R^d:|a_i|\le c_i,\quad\forall i\in[d]\}.
\]
Here $w_i$ is the fraction of the squared action-norm budget allocated
to direction $i$. Every $a\in\mathcal A(w)$ satisfies
\[
    \|a\|_2^2=\sum_{i=1}^d a_i^2
    \le\sum_{i=1}^d c_i^2
    =L^2\sum_{i=1}^d w_i\le L^2.
\]

\paragraph{Realizability of the target spectrum.}
We restrict to geometries that can realize $\boldsymbol{\lambda}$ using $N$ legal
offline actions.

\theoremstyle{definition}
\newtheorem{definition}{Definition}

\begin{definition}[Realizable spectral geometry]
\label{def:realizable-w}
For a target spectrum $\boldsymbol{\lambda}=(\lambda_1(\Sigma_0),\ldots,\lambda_d(\Sigma_0))$,
let $\mathcal W_N(\boldsymbol{\lambda})$ be the collection of all
$w\in\mathbb R_+^d$ with $\sum_{i=1}^d w_i\le1$ for which there
exist fixed actions $b_1,\ldots,b_N\in\mathcal A(w)$ satisfying
\[
    \boxed{\sum_{s=1}^N b_sb_s^\top
    =\operatorname{diag}(\lambda_1(\Sigma_0),\ldots,\lambda_d(\Sigma_0)).}
\]
\end{definition}

For every $w\in\mathcal W_N(\boldsymbol{\lambda})$, the bounds
$|b_{s,i}|\le c_i=L\sqrt{w_i}$ imply
\[
    \lambda_i(\Sigma_0)=\sum_{s=1}^N b_{s,i}^2\le NL^2w_i,
    \qquad
    \boxed{w_i\ge\frac{\lambda_i(\Sigma_0)}{NL^2}.}
\]
This coordinate-wise condition is necessary but not sufficient:
the off-diagonal entries must also vanish,
$\sum_{s=1}^N b_{s,i}b_{s,j}=0$ for $i\neq j$.
We therefore retain the exact realizability set
$\mathcal W_N(\boldsymbol{\lambda})$.

\subsection{Main lower bound}\label{Main lower bound}

For $w\in\mathcal W_N(\boldsymbol{\lambda})$, define the directional difficulty
\[
    D_i(w_i):=\min\left\{
        \frac{S L\sqrt{w_i}}{\sqrt d},
        \frac{1}{\sqrt T},
        L v_i\sqrt{w_i}
        +\frac{1}{\sqrt{T+\dfrac{\lambda_i(\Sigma_0)}{L^2w_i}}}
    \right\}.
\]
If $w_i=0$, we use the convention $D_i(0)=0$.

\begin{theorem}[Spectral lower bound with directional bias]
\label{thm:new-spectral-lb}
Fix $d,T,N,L,S,V$, a target spectrum
$\boldsymbol{\lambda}=(\lambda_1,\ldots,\lambda_d)$, and directional bias budgets
$v=(v_1,\ldots,v_d)$ satisfying $\sum_{i=1}^d v_i^2\le V^2$.
For every $w\in\mathcal W_N(\boldsymbol{\lambda})$, there exist a common action set
$\mathcal A(w)$ and a fixed offline action sequence $b_{1:N}$ with
\[
    \Sigma_0:=\sum_{s=1}^N b_sb_s^\top
    =\operatorname{diag}(\lambda_1(\Sigma_0),\ldots,\lambda_d(\Sigma_0))
\]
such that, for every non-anticipatory policy $\pi$, there exists a
Gaussian hybrid linear bandit instance sharing the same
$\mathcal A(w)$, $b_{1:N}$, $\Sigma_0$, and bias certificate $V$ for
which
\[
    \mathbb E^\pi[R_T\mid b_{1:N}]
    \ge c_0 T\sum_{i=1}^d D_i(w_i),
\]
where $c_0>0$ is a universal numerical constant.
Consequently,
\[
\boxed{
    R_T^\star(\boldsymbol{\lambda},v)
    \ge c_0 T\sup_{w\in\mathcal W_N(\boldsymbol{\lambda})}
    \sum_{i=1}^d\min\left\{
        \frac{S L\sqrt{w_i}}{\sqrt d},
        \frac{1}{\sqrt T},
        L v_i\sqrt{w_i}
        +\frac{1}{\sqrt{T+\dfrac{\lambda_i (\Sigma_0)}{L^2w_i}}}
    \right\}.
}
\]
Here $R_T^\star(\boldsymbol{\lambda},v)$ denotes the minimax regret over this
spectrum-constrained problem class.
\end{theorem}

\begin{remark}[A concrete universal constant]
The proof permits $c_0=e^{-1/16}/32$; its exact value is immaterial
for the rate interpretation.
\end{remark}

\begin{remark}[Relation to the simplified main-text statement]\label{Relation to the simplified main-text statement}
The term $SL\sqrt{w_i}/\sqrt d$ in
Theorem~\ref{thm:new-spectral-lb} enforces
$\|\theta_\star\|_2\le S$ in the hard-instance construction.
Whenever
\[
\frac{SL\sqrt{w_i}}{\sqrt d}
\ge
\min\left\{
\frac1{\sqrt T},
Lv_i\sqrt{w_i}
+\frac1{\sqrt{T+\lambda_i(\Sigma_0)/(L^2w_i)}}
\right\},
\qquad i\text{ with }w_i>0,
\]
this term is nonbinding, yielding Theorem~\ref{th2} with the same
$c_0$. For brevity, the main text uses this specialization to focus
on offline coverage and directional bias; the full statement also
applies when the condition fails.
\end{remark}

The proof fixes a realizable geometry and offline design, constructs
a $2^d$-element hard family with bounded neighboring KL divergence,
and combines coordinate-wise regret with Bretagnolle--Huber testing
and hypercube averaging.

\subsection{Fixing the Action Geometry and Offline Design}
\label{subsec:proof-fix-geometry}

Fix $w=(w_1,\ldots,w_d)\in\mathcal W_N(\boldsymbol{\lambda} )$.
By Definition~\ref{def:realizable-w}, choose fixed
$b_1,\ldots,b_N\in\mathcal A(w)$ satisfying
\begin{equation}
    \sum_{s=1}^N b_sb_s^\top
    =\operatorname{diag}(\lambda_1(\Sigma_0),\ldots,\lambda_d  (\Sigma_0)).
    \label{eq:proof-offline-gram}
\end{equation}
In particular,
\begin{equation}
    \sum_{s=1}^N b_{s,i}^2=\lambda_i  (\Sigma_0),\qquad i\in[d].
    \label{eq:proof-diagonal-energy}
\end{equation}
The action set $\mathcal A(w)$, sequence $b_{1:N}$, and Gram matrix
$\Sigma_0$ remain fixed across all hard instances.
If $w_i=0$, then $c_i=b_{s,i}=\lambda_i  (\Sigma_0)=0$ for every $s$, and
$D_i(0)=0$. Divisions by $c_i$ below concern only active coordinates
$c_i>0$; inactive coordinates have zero parameter amplitude.

\subsection{Construction of the Hard Family}
\label{subsec:proof-hard-family}

Define the reward-scale hard separation
\begin{equation}
    \rho_i:=\kappa D_i(w_i),\qquad\kappa:=\frac18.
    \label{eq:def-rho}
\end{equation}
For active directions, set
\[
    h_i^{\rm on}:=\frac{\rho_i}{c_i},\qquad
    h_i^{\rm off}:=(h_i^{\rm on}-v_i)_+,\qquad
    (z)_+:=\max\{z,0\}.
\]
Set $h_i^{\rm on}=h_i^{\rm off}=0$ when $c_i=0$.
The offline amplitude uses the available bias budget to suppress
the offline signal: if $v_i\ge h_i^{\rm on}$, offline observations
carry no information about the $i$-th online sign.
Let $\mathcal U:=\{-1,+1\}^d$. For each
$u=(u_1,\ldots,u_d)\in\mathcal U$, define
\begin{equation}
    \theta_u^\star:=\sum_{i=1}^d u_i h_i^{\rm on}e_i,
    \qquad
    \theta_u^{\mathrm{off}}:=\sum_{i=1}^d u_i h_i^{\rm off}e_i.
    \label{eq:hard-parameters}
\end{equation}
Only this parameter pair varies across the $2^d$ environments;
their action set, offline actions, Gram matrix, and bias certificate
are common. As shown below, $\rho_i$ lower-bounds the regret
contribution of an action with the wrong sign in coordinate $i$.

\subsubsection{Validity of the Hard Parameters}
\label{subsubsec:proof-validity}

Since $D_i(w_i)\le SL\sqrt{w_i}/\sqrt d=Sc_i/\sqrt d$,
\eqref{eq:def-rho} gives $h_i^{\rm on}\le\kappa S/\sqrt d$.
Consequently,
\[
    \|\theta_u^\star\|_2^2
    =\sum_{i=1}^d(h_i^{\rm on})^2
    \le\kappa^2 S^2\le S^2,
    \qquad
    \|\theta_u^{\mathrm{off}}\|_2
    \le\|\theta_u^\star\|_2\le S,
\]
where the second inequality uses
$0\le h_i^{\rm off}\le h_i^{\rm on}$.
Moreover, $h_i^{\rm on}-h_i^{\rm off}
=\min\{h_i^{\rm on},v_i\}\le v_i$, so
\[
    \|\theta_u^\star-\theta_u^{\mathrm{off}}\|_2^2
    =\sum_{i=1}^d(h_i^{\rm on}-h_i^{\rm off})^2
    \le\sum_{i=1}^d v_i^2\le V^2.
\]
Thus all parameter-norm and directional bias constraints hold.

\subsubsection{Offline and Online Reward Distributions}
\label{subsubsec:proof-reward-distributions}

For the fixed offline actions and the learner's online choices
$a_t\in\mathcal A(w)$, observations are
\[
\begin{aligned}
    y_s&=\langle b_s,\theta_u^{\mathrm{off}}\rangle
          +\eta_s^{\mathrm{off}},\qquad s=1,\ldots,N,\\
    x_t&=\langle a_t,\theta_u^\star\rangle
          +\eta_t,\qquad t=1,\ldots,T.
\end{aligned}
\]
Here $\eta_s^{\mathrm{off}}\overset{\mathrm{i.i.d.}}{\sim}\mathcal N(0,1)$
and $\eta_t\overset{\mathrm{i.i.d.}}{\sim}\mathcal N(0,1)$,
with the two sequences mutually independent.
Standard Gaussian noise is $1$-sub-Gaussian, so these instances
belong to the original noise model.

\subsection{Coordinate-Wise Regret Lower Bound}
\label{subsec:proof-coordinate-regret}

\begin{lemma}[Coordinate-wise regret decomposition]
\label{lem:coordinate-regret}
For every $u\in\mathcal U$, an optimal action is
$a^\star(u)=\sum_{i=1}^d u_i c_i e_i$.
For every $a_t\in\mathcal A(w)$,
\begin{equation}
    r_t(u)\ge\sum_{i=1}^d\rho_i
    \mathbf 1\left\{u_i a_{t,i}\le0\right\},
    \label{eq:coordinate-regret-lower}
\end{equation}
where $r_t(u):=\langle a^\star(u),\theta_u^\star\rangle
-\langle a_t,\theta_u^\star\rangle$.
\end{lemma}

\begin{proof}
Over $\mathcal A(w)=\prod_{i=1}^d[-c_i,c_i]$, reward maximization
separates coordinate-wise, giving $a_i^\star(u)=u_ic_i$ and
\[
    r_t(u)=\sum_{i=1}^d h_i^{\rm on}(c_i-u_i a_{t,i}).
\]
Every summand is nonnegative since $|a_{t,i}|\le c_i$.
If $u_i a_{t,i}\le0$, it is at least
$c_i h_i^{\rm on}=\rho_i$, proving
\eqref{eq:coordinate-regret-lower}.
\end{proof}

\subsection{KL Divergence Between Neighboring Hard Instances}
\label{subsec:proof-kl}

For $u\in\mathcal U$ and $i\in[d]$, let $u^{(i)}$ be its neighbor
obtained by flipping coordinate $i$:
$u_i^{(i)}=-u_i$ and $u_j^{(i)}=u_j$ for $j\neq i$.
Let $\mathbb P_u^\pi$ be the joint law, conditional on $b_{1:N}$,
of the offline observations, online actions and observations, and
policy randomization under instance $u$ and policy $\pi$.
The learner observes $\mathcal D_0=\{(b_s,y_s)\}_{s=1}^N$ before
online interaction. With
\[
    \mathcal H_{t-1}:=
    \sigma(y_{1:N},a_1,x_1,\ldots,a_{t-1},x_{t-1}),
\]
the non-anticipatory policy selects $a_t$ using
$\pi_t(\cdot\mid\mathcal H_{t-1})$; these kernels are identical
across environments.

\subsubsection{Offline KL Divergence}

By \eqref{eq:hard-parameters},
$\theta_u^{\mathrm{off}}-\theta_{u^{(i)}}^{\mathrm{off}}
=2u_i h_i^{\rm off}e_i$.
Independence of the unit-variance Gaussian observations and
\eqref{eq:proof-diagonal-energy} give
\[
\begin{aligned}
    \mathrm{KL}_i^{\rm off}
    &:=\mathrm{KL}\left(
        \mathbb P_u^\pi(y_{1:N})\,\Vert\,
        \mathbb P_{u^{(i)}}^\pi(y_{1:N})\right)\\
    &=\frac12\sum_{s=1}^N
      \left\langle b_s,
        \theta_u^{\mathrm{off}}-\theta_{u^{(i)}}^{\mathrm{off}}
      \right\rangle^2
      =2\lambda_i  (\Sigma_0)(h_i^{\rm off})^2.
\end{aligned}
\]
Since $h_i^{\rm off}=(\rho_i-c_iv_i)_+/c_i$ on active coordinates,
\begin{equation}
    \mathrm{KL}_i^{\rm off}
    =2\frac{\lambda_i  (\Sigma_0)}{c_i^2}(\rho_i-c_iv_i)_+^2.
    \label{eq:offline-kl-final}
\end{equation}
This term expresses the offline information supplied by $\lambda_i  (\Sigma_0)$.

\subsubsection{Adaptive Online KL Divergence}

Similarly, $\theta_u^\star-\theta_{u^{(i)}}^\star
=2u_i h_i^{\rm on}e_i$.
Given the same history, the action-selection kernels coincide and
contribute zero conditional KL. The conditional rewards are
$\mathcal N(\langle a_t,\theta_u^\star\rangle,1)$ and
$\mathcal N(\langle a_t,\theta_{u^{(i)}}^\star\rangle,1)$.
Using $\mathrm{KL}(\mathcal N(\mu,1)\Vert\mathcal N(\mu',1))
=\frac12(\mu-\mu')^2$, the chain rule, and $|a_{t,i}|\le c_i$,
\[
\begin{aligned}
    \mathrm{KL}_i^{\rm on}
    &=\frac12\mathbb E_u^\pi\left[
        \sum_{t=1}^T
        \langle a_t,\theta_u^\star-\theta_{u^{(i)}}^\star\rangle^2
        \,\middle|\,b_{1:N}\right]\\
    &=2(h_i^{\rm on})^2\mathbb E_u^\pi\left[
        \sum_{t=1}^T a_{t,i}^2\,\middle|\,b_{1:N}\right]
      \le2T(h_i^{\rm on})^2c_i^2=2T\rho_i^2.
\end{aligned}
\]

\subsubsection{Total Pairwise KL Divergence}

\begin{lemma}[Pairwise KL bound]
\label{lem:pairwise-kl}
For every $u\in\mathcal U$ and every active direction $i$,
\begin{equation}
    \mathrm{KL}\left(\mathbb P_u^\pi\Vert\mathbb P_{u^{(i)}}^\pi\right)
    \le2\left[T\rho_i^2
        +\frac{\lambda_i(\Sigma_0)}{L^2w_i}
        \left(\rho_i-Lv_i\sqrt{w_i}\right)_+^2\right].
    \label{eq:total-pairwise-kl}
\end{equation}
\end{lemma}

\begin{proof}
The chain rule adds the offline term \eqref{eq:offline-kl-final}
to the online contribution, bounded by $2T\rho_i^2$.
Substituting $c_i=L\sqrt{w_i}$ gives
\eqref{eq:total-pairwise-kl}.
\end{proof}

\subsection{Choice of the Hard Signal and Constant Pairwise KL}
\label{subsec:proof-critical-radius}

\begin{lemma}[Constant pairwise KL]
\label{lem:constant-kl}
For every $u\in\mathcal U$ and every active direction $i$,
\begin{equation}
    \mathrm{KL}\left(\mathbb P_u^\pi\Vert\mathbb P_{u^{(i)}}^\pi\right)
    \le\frac1{16}.
    \label{eq:constant-kl}
\end{equation}
\end{lemma}

\begin{proof}
By \eqref{eq:def-rho} and $D_i(w_i)\le1/\sqrt T$,
$\rho_i\le1/(8\sqrt T)$ and $T\rho_i^2\le1/64$.
Also,
\[
    \rho_i\le\frac18\left(c_iv_i
          +\frac1{\sqrt{T+\lambda_i(\Sigma_0)/c_i^2}}\right),
    \qquad
    \rho_i-c_iv_i
    \le-\frac78c_iv_i
          +\frac1{8\sqrt{T+\lambda_i(\Sigma_0)/c_i^2}}.
\]
Since $c_iv_i\ge0$, taking positive parts yields
\[
    (\rho_i-c_iv_i)_+
    \le\frac1{8\sqrt{T+\lambda_i(\Sigma_0)/c_i^2}},
    \qquad
    \frac{\lambda_i(\Sigma_0)}{c_i^2}(\rho_i-c_iv_i)_+^2
    \le\frac1{64}\frac{\lambda_i(\Sigma_0)/c_i^2}{T+\lambda_i(\Sigma_0)/c_i^2}
    \le\frac1{64}.
\]
Lemma~\ref{lem:pairwise-kl} therefore bounds the total KL by
$2(1/64+1/64)=1/16$, proving \eqref{eq:constant-kl}.
\end{proof}

In \eqref{eq:total-pairwise-kl}, $T\rho_i^2$ bounds the online
information about the $i$-th sign, while
$\lambda_i(\Sigma_0)(\rho_i-Lv_i\sqrt{w_i})_+^2/(L^2w_i)$ represents the
offline information remaining after directional bias.

\subsection{A Testing Lower Bound at Each Online Round}
\label{subsec:proof-testing}

For each round $t$, define the decision-time sigma-field
\[
    \mathcal G_t:=
    \sigma(y_{1:N},a_1,x_1,\ldots,a_{t-1},x_{t-1},a_t),
\]
and let $\mathbb P_{u,t}^\pi$ be the restriction of
$\mathbb P_u^\pi$ to $\mathcal G_t$.
Data processing and \eqref{eq:constant-kl} give
\[
    \mathrm{KL}\left(
        \mathbb P_{u,t}^\pi\Vert\mathbb P_{u^{(i)},t}^\pi
    \right)\le\frac1{16}.
\]
Fix $u\in\mathcal U$, $i\in[d]$, and $t\in[T]$, and set
$E_{u,i,t}:=\{u_i a_{t,i}>0\}$.
Its complement is the sign-error event under $u$, while
$E_{u,i,t}\subseteq\{u_i^{(i)}a_{t,i}\le0\}$ is a sign-error
event under $u^{(i)}$.
The Bretagnolle--Huber inequality states that, for probability
measures $P,Q$ and a measurable event $E$,
\begin{equation}
    P(E^c)+Q(E)
    \ge\frac12\exp\left\{-\mathrm{KL}(P\Vert Q)\right\}.
    \label{eq:bretagnolle-huber}
\end{equation}
Applied to the decision-time laws, it yields
\begin{equation}
\begin{aligned}
    &\mathbb P_u^\pi\left(
        u_i a_{t,i}\le0\,\middle|\,b_{1:N}\right)\\
    &\qquad+\mathbb P_{u^{(i)}}^\pi\left(
        u_i^{(i)}a_{t,i}\le0\,\middle|\,b_{1:N}\right)
    \ge\frac12e^{-1/16}.
\end{aligned}
\label{eq:pair-error-probability}
\end{equation}

\subsection{Hypercube Averaging}
\label{subsec:proof-assouad}

For fixed $i,t$, partition $\mathcal U=\{-1,+1\}^d$ into its
$2^{d-1}$ disjoint pairs $\{u,u^{(i)}\}$.
Summing \eqref{eq:pair-error-probability} once over each pair and
dividing by $2^d$ gives
\[
    \frac1{2^d}\sum_{u\in\mathcal U}
    \mathbb P_u^\pi\left(u_i a_{t,i}\le0\,\middle|\,b_{1:N}\right)
    \ge\frac14e^{-1/16}.
\]
Hence \eqref{eq:coordinate-regret-lower} implies
\[
\begin{aligned}
    \frac1{2^d}\sum_{u\in\mathcal U}
    \mathbb E_u^\pi[R_T\mid b_{1:N}]
    &\ge\sum_{t=1}^T\sum_{i=1}^d\rho_i
    \left[\frac1{2^d}\sum_{u\in\mathcal U}
    \mathbb P_u^\pi\left(u_i a_{t,i}\le0\,\middle|\,b_{1:N}\right)
    \right]\\
    &\ge\frac14e^{-1/16}T\sum_{i=1}^d\rho_i.
\end{aligned}
\]
Substituting \eqref{eq:def-rho},
\begin{equation}
    \frac1{2^d}\sum_{u\in\mathcal U}
    \mathbb E_u^\pi\left[R_T\,\middle|\,b_{1:N}\right]
    \ge\frac{e^{-1/16}}{32}T\sum_{i=1}^d D_i(w_i).
    \label{eq:average-regret-lb}
\end{equation}

\subsection{Completion of the Proof}
\label{subsec:proof-completion}

\begin{proof}[Proof of Theorem~\ref{thm:new-spectral-lb}]
For arbitrary $w\in\mathcal W_N(\boldsymbol{\lambda})$, fix a witnessing
$b_{1:N}$. All constructed instances are valid and share
$\mathcal A(w)$, $b_{1:N}$, $\Sigma_0$, and $V$.
For every non-anticipatory policy $\pi$, the average bound
\eqref{eq:average-regret-lb} ensures some $u_\pi\in\mathcal U$ with
\[
    \mathbb E_{u_\pi}^\pi[R_T\mid b_{1:N}]
    \ge\frac{e^{-1/16}}{32}T\sum_{i=1}^d D_i(w_i).
\]
Thus $\inf_\pi\sup_{u\in\mathcal U}
\mathbb E_u^\pi[R_T\mid b_{1:N}]$ satisfies the same bound.
Since the construction applies to every realizable $w$, the
minimax regret over the spectrum-constrained class satisfies
\begin{equation}
    R_T^\star(\boldsymbol{\lambda},v)
    \ge\frac{e^{-1/16}}{32}
    T\sup_{w\in\mathcal W_N(\boldsymbol{\lambda})}\sum_{i=1}^d D_i(w_i).
    \label{eq:main-lower-bound-proof}
\end{equation}
Substituting the definition of $D_i(w_i)$ proves
Theorem~\ref{thm:new-spectral-lb} with $c_0=e^{-1/16}/32$.
\end{proof}

\subsection{Comparison with the unbiased spectral lower bound}
\label{app:unbiased-comparison}

Throughout this comparison, $d,N,T\ge1$ and $L,S>0$.
We first consider $\lambda_i(\Sigma_0)>0$ for every $i$; zero eigenvalues are discussed below.

\paragraph{Unbiased reduction and normalization.}
When $v_i=0$ for all $i$, the statistical term is at most $T^{-1/2}$, so our directional difficulty reduces to
\[
D_i^{(0)}(w_i)=
\min\left\{\frac{SL\sqrt{w_i}}{\sqrt d},
\frac1{\sqrt{T+\lambda_i(\Sigma_0)/(L^2w_i)}}\right\}.
\]
For $w_i>0$, the parameter-radius cap is nonbinding exactly when
\begin{equation}
TL^2w_i+\lambda_i(\Sigma_0)\ge\frac{d}{S^2}.
\label{eq:unbiased-radius}
\end{equation}
Indeed, dividing the comparison of the two entries by $L\sqrt{w_i}$ gives
$S/\sqrt d\ge1/\sqrt{TL^2w_i+\lambda_i(\Sigma_0)}$, which is equivalent to \eqref{eq:unbiased-radius}.
Define the normalized eigenvalues $\mu_i:=\lambda_i(\Sigma_0)/(NL^2)$.
Then
\begin{equation}
\frac{T}{\sqrt{T+\lambda_i(\Sigma_0)/(L^2w_i)}}
=\frac{\sqrt T}{\sqrt{1+(N/T)\mu_i/w_i}}.
\label{eq:unbiased-normalization}
\end{equation}
Thus, $N$ is already contained in our unnormalized spectrum $\boldsymbol{\lambda}$; it becomes explicit after normalization.

\paragraph{Comparison of the spectral expressions.}
For a direct comparison, use full-budget geometries $\sum_iw_i=1$, for which $\max_{a\in\mathcal A(w)}\|a\|_2^2=L^2$.
The average offline Gram matrix is $V_{\pi_{\mathrm{off}}}=\Sigma_0/N$.
Consequently, $\mu_i$ agrees with the normalized spectrum used by \citet{vijayan2025regret}, whose symbol $v_i$ denotes a normalized eigenvalue rather than a bias budget.
Write
\[
\Delta_d:=\{w\ge0:\textstyle\sum_iw_i=1\},\qquad
\mathcal D(\mu):=\{w\in\Delta_d:w_i\ge\mu_i\ \forall i\},\qquad
F(w;\mu):=\sum_{i=1}^d\frac1{\sqrt{1+(N/T)\mu_i/w_i}}.
\]
Proposition~4.9 of \citet{vijayan2025regret} gives, for their stated minimax problem class,
\[
\mathcal R_T^{\mathrm{Vij}}(\mu)
\ge \frac{e^{-2}}8\sqrt T\sup_{w\in\mathcal D(\mu)}F(w;\mu).
\]
For our construction, let $\mathcal W_N(\boldsymbol{\lambda})$ denote the exact realizability set and define
\[
\mathcal G:=
\left\{w\in\mathcal W_N(\boldsymbol{\lambda})\cap\Delta_d:
TL^2w_i+\lambda_i(\Sigma_0)\ge d/S^2\ \forall i\right\}.
\]
Whenever $\mathcal G$ is nonempty, our theorem and \eqref{eq:unbiased-normalization} yield
\[
R_T^\star(\boldsymbol{\lambda},0)\ge c_0\sqrt T\sup_{w\in\mathcal G}F(w;\mu).
\]
Restricting to full-budget weights loses nothing within this nontruncated regime: enlarging widths preserves the offline design and \eqref{eq:unbiased-radius}, while increasing each statistical summand.
Every realizable geometry satisfies $\lambda_i(\Sigma_0)\le NL^2w_i$, hence $\mathcal G\subseteq\mathcal D(\mu)$.
The objectives are therefore identical, but their optimization domains need not coincide.
In particular, the coordinate inequalities alone do not establish exact realizability with $N$ offline actions, and our parameter-radius condition must also be retained.

\paragraph{A sufficient condition for coincident optimization domains.}
Suppose $\sum_i\mu_i\le1$ and $N=m2^d$ for an integer $m\ge1$.
For each $\varepsilon\in\{-1,+1\}^d$, take $m$ copies of
\[
b_\varepsilon=\sum_{i=1}^d\varepsilon_i\sqrt{\lambda_i(\Sigma_0)/N}\,q_i.
\]
For every $w\in\mathcal D(\mu)$, these actions belong to $\mathcal A(w)$ because $\sqrt{\lambda_i(\Sigma_0)/N}\le L\sqrt{w_i}$.
Sign symmetry cancels all cross terms, while each diagonal energy equals $\lambda_i(\Sigma_0)$, giving $\sum_{s=1}^N b_sb_s^\top=\Sigma_0$.
If additionally $S^2\lambda_{\min}(\Sigma_0)\ge d$, then \eqref{eq:unbiased-radius} holds throughout $\mathcal D(\mu)$.
Under these sufficient conditions, $\mathcal G=\mathcal D(\mu)$, and the two spectral lower-bound expressions coincide up to universal constants.
This identifies their rate expressions, not their underlying minimax problem classes.

\paragraph{Zero eigenvalues.}
For $\lambda_i(\Sigma_0)=0$ and $w_i>0$, \eqref{eq:unbiased-normalization} remains valid and gives a contribution $\sqrt T$ when \eqref{eq:unbiased-radius} holds.
If $w_i=0$, our entire directional contribution is zero by convention.
These distinctions must be preserved when comparing boundary cases.}


\begin{thebibliography}{30}
\providecommand{\natexlab}[1]{#1}
\providecommand{\url}[1]{\texttt{#1}}
\expandafter\ifx\csname urlstyle\endcsname\relax
  \providecommand{\doi}[1]{doi: #1}\else
  \providecommand{\doi}{doi: \begingroup \urlstyle{rm}\Url}\fi

\bibitem[Abbasi{-}Yadkori et~al.(2011)Abbasi{-}Yadkori, P{\'{a}}l, and
  Szepesv{\'{a}}ri]{DBLP:conf/nips/Abbasi-YadkoriPS11}
Yasin Abbasi{-}Yadkori, D{\'{a}}vid P{\'{a}}l, and Csaba Szepesv{\'{a}}ri.
\newblock Improved algorithms for linear stochastic bandits.
\newblock In \emph{{NIPS}}, pp.\  2312--2320, 2011.

\bibitem[Agrawal \& Goyal(2012)Agrawal and Goyal]{agrawal2012analysis}
Shipra Agrawal and Navin Goyal.
\newblock Analysis of thompson sampling for the multi-armed bandit problem.
\newblock In \emph{Conference on learning theory}, pp.\  39.1--39.26. JMLR
  Workshop and Conference Proceedings, 2012.

\bibitem[Agrawal \& Goyal(2013)Agrawal and Goyal]{DBLP:conf/icml/AgrawalG13}
Shipra Agrawal and Navin Goyal.
\newblock Thompson sampling for contextual bandits with linear payoffs.
\newblock In \emph{{ICML} {(3)}}, volume~28 of \emph{{JMLR} Workshop and
  Conference Proceedings}, pp.\  127--135. JMLR.org, 2013.

\bibitem[Besbes et~al.(2022)Besbes, Ma, and Mouchtaki]{besbes2022beyond}
Omar Besbes, Will Ma, and Omar Mouchtaki.
\newblock Beyond iid: Data-driven decision-making in heterogeneous
  environments.
\newblock In \emph{Advances in Neural Information Processing Systems},
  volume~35, pp.\  23979--23991, 2022.

\bibitem[Blanchet et~al.(2019)Blanchet, Kang, and Murthy]{blanchet2019robust}
Jose Blanchet, Yang Kang, and Karthyek Murthy.
\newblock Robust wasserstein profile inference and applications to machine
  learning.
\newblock \emph{Journal of Applied Probability}, 56\penalty0 (3):\penalty0
  830--857, 2019.

\bibitem[Cheung \& Lyu(2024)Cheung and Lyu]{DBLP:conf/icml/CheungL24}
Wang~Chi Cheung and Lixing Lyu.
\newblock Leveraging (biased) information: Multi-armed bandits with offline
  data.
\newblock In \emph{{ICML}}. OpenReview.net, 2024.

\bibitem[Crammer et~al.(2008)Crammer, Kearns, and Wortman]{crammer2008learning}
Koby Crammer, Michael Kearns, and Jennifer Wortman.
\newblock Learning from multiple sources.
\newblock \emph{Journal of Machine Learning Research}, 9\penalty0
  (57):\penalty0 1757--1774, 2008.
\newblock URL \url{http://jmlr.org/papers/v9/crammer08a.html}.

\bibitem[Dani et~al.(2008)Dani, Hayes, and Kakade]{DBLP:conf/colt/DaniHK08}
Varsha Dani, Thomas~P. Hayes, and Sham~M. Kakade.
\newblock Stochastic linear optimization under bandit feedback.
\newblock In \emph{{COLT}}, pp.\  355--366. Omnipress, 2008.

\bibitem[Geng et~al.(2021)Geng, Lin, Nair, Hao, Xiang, and
  Fan]{geng2021comparison}
Tong Geng, Xiliang Lin, Harikesh~S Nair, Jun Hao, Bin Xiang, and Shurui Fan.
\newblock Comparison lift: Bandit-based experimentation system for online
  advertising.
\newblock In \emph{Proceedings of the AAAI Conference on Artificial
  Intelligence}, volume~35, pp.\  15117--15126, 2021.

\bibitem[Hao et~al.(2023)Hao, Jain, Lattimore, Roy, and
  Wen]{DBLP:conf/icml/HaoJLRW23}
Botao Hao, Rahul Jain, Tor Lattimore, Benjamin~Van Roy, and Zheng Wen.
\newblock Leveraging demonstrations to improve online learning: Quality
  matters.
\newblock In \emph{{ICML}}, volume 202 of \emph{Proceedings of Machine Learning
  Research}, pp.\  12527--12545. {PMLR}, 2023.

\bibitem[Kapp(2006)]{kapp2006ethical}
Marshall~B Kapp.
\newblock Ethical and legal issues in research involving human subjects: do you
  want a piece of me?
\newblock \emph{Journal of clinical pathology}, 59\penalty0 (4):\penalty0
  335--339, 2006.

\bibitem[Lattimore \& Szepesv{\'a}ri(2020)Lattimore and
  Szepesv{\'a}ri]{lattimore2020bandit}
Tor Lattimore and Csaba Szepesv{\'a}ri.
\newblock \emph{Bandit algorithms}.
\newblock Cambridge University Press, 2020.

\bibitem[Li et~al.(2022)Li, Ma, and Srebro]{DBLP:conf/nips/LiMS22}
Gene Li, Cong Ma, and Nati Srebro.
\newblock Pessimism for offline linear contextual bandits using {$\ell_p$}
  confidence sets.
\newblock In \emph{Advances in Neural Information Processing Systems},
  volume~35, pp.\  20974--20987, 2022.

\bibitem[Li et~al.(2010)Li, Chu, Langford, and Schapire]{li2010contextual}
Lihong Li, Wei Chu, John Langford, and Robert~E Schapire.
\newblock A contextual-bandit approach to personalized news article
  recommendation.
\newblock In \emph{Proceedings of the 19th international conference on World
  wide web}, pp.\  661--670, 2010.

\bibitem[Liu et~al.(2025)Liu, Dai, Zuo, Wang, Joe-Wong, Lui, and
  Chen]{liu2025offline}
Xutong Liu, Xiangxiang Dai, Jinhang Zuo, Siwei Wang, Carlee Joe-Wong, John Lui,
  and Wei Chen.
\newblock Offline learning for combinatorial multi-armed bandits.
\newblock \emph{arXiv preprint arXiv:2501.19300}, 2025.

\bibitem[Lu et~al.(2021)Lu, Xu, and Tewari]{DBLP:journals/corr/abs-2108-04782}
Yangyi Lu, Ziping Xu, and Ambuj Tewari.
\newblock Bandit algorithms for precision medicine.
\newblock \emph{CoRR}, abs/2108.04782, 2021.

\bibitem[Oetomo et~al.(2023)Oetomo, Perera, Borovica{-}Gajic, and
  Rubinstein]{DBLP:journals/kais/OetomoPBR23}
Bastian Oetomo, R.~Malinga Perera, Renata Borovica{-}Gajic, and Benjamin I.~P.
  Rubinstein.
\newblock Cutting to the chase with warm-start contextual bandits.
\newblock \emph{Knowl. Inf. Syst.}, 65\penalty0 (9):\penalty0 3533--3565, 2023.

\bibitem[Qu et~al.(2025)Qu, Shi, Panaganti, You, and
  Wierman]{DBLP:conf/aistats/QuSPYW25}
Chengrui Qu, Laixi Shi, Kishan Panaganti, Pengcheng You, and Adam Wierman.
\newblock Hybrid transfer reinforcement learning: Provable sample efficiency
  from shifted-dynamics data.
\newblock In \emph{{AISTATS}}, volume 258 of \emph{Proceedings of Machine
  Learning Research}, pp.\  1054--1062. {PMLR}, 2025.

\bibitem[Rashidinejad et~al.(2021)Rashidinejad, Zhu, Ma, Jiao, and
  Russell]{DBLP:conf/nips/RashidinejadZMJ21}
Paria Rashidinejad, Banghua Zhu, Cong Ma, Jiantao Jiao, and Stuart Russell.
\newblock Bridging offline reinforcement learning and imitation learning: {A}
  tale of pessimism.
\newblock In \emph{NeurIPS}, pp.\  11702--11716, 2021.

\bibitem[Shivaswamy \& Joachims(2012)Shivaswamy and
  Joachims]{shivaswamy2012multi}
Pannagadatta Shivaswamy and Thorsten Joachims.
\newblock Multi-armed bandit problems with history.
\newblock In \emph{Artificial intelligence and statistics}, pp.\  1046--1054.
  PMLR, 2012.

\bibitem[Si et~al.(2023)Si, Zhang, Zhou, and Blanchet]{si2023distributionally}
Nian Si, Fan Zhang, Zhengyuan Zhou, and Jose Blanchet.
\newblock Distributionally robust batch contextual bandits.
\newblock \emph{Management Science}, 69\penalty0 (10):\penalty0 5772--5793,
  2023.

\bibitem[Song et~al.(2023)Song, Zhou, Sekhari, Bagnell, Krishnamurthy, and
  Sun]{DBLP:conf/iclr/0001ZSBK023}
Yuda Song, Yifei Zhou, Ayush Sekhari, Drew Bagnell, Akshay Krishnamurthy, and
  Wen Sun.
\newblock Hybrid {RL:} using both offline and online data can make {RL}
  efficient.
\newblock In \emph{{ICLR}}. OpenReview.net, 2023.

\bibitem[Tan \& Xu(2024)Tan and Xu]{DBLP:conf/rlc/TanX24}
Kevin Tan and Ziping Xu.
\newblock A natural extension to online algorithms for hybrid {RL} with limited
  coverage.
\newblock \emph{{RLJ}}, 3:\penalty0 1252--1264, 2024.

\bibitem[Tan et~al.(2024)Tan, Fan, and Wei]{DBLP:conf/nips/TanF024}
Kevin Tan, Wei Fan, and Yuting Wei.
\newblock Hybrid reinforcement learning breaks sample size barriers in linear
  mdps.
\newblock In \emph{NeurIPS}, 2024.

\bibitem[Valko et~al.(2014)Valko, Munos, Kveton, and
  Koc{\'a}k]{valko2014spectral}
Michal Valko, R{\'e}mi Munos, Branislav Kveton, and Tom{\'a}{\v{s}} Koc{\'a}k.
\newblock Spectral bandits for smooth graph functions.
\newblock In \emph{Proceedings of the 31st International Conference on Machine
  Learning}, pp.\  46--54. PMLR, 2014.

\bibitem[Vijayan et~al.(2025)Vijayan, Suggala, Shanmugam, and
  Pal]{vijayan2025regret}
Sushant Vijayan, Arun Suggala, Karthikeyan Shanmugam, and Soumyabrata Pal.
\newblock Regret minimization in linear bandits with offline data via extended
  d-optimal exploration.
\newblock \emph{arXiv preprint arXiv:2508.08420}, 2025.

\bibitem[Wagenmaker \& Pacchiano(2023)Wagenmaker and
  Pacchiano]{wagenmaker2023leveraging}
Andrew Wagenmaker and Aldo Pacchiano.
\newblock Leveraging offline data in online reinforcement learning.
\newblock In \emph{International Conference on Machine Learning}, pp.\
  35300--35338. PMLR, 2023.

\bibitem[Wang et~al.(2025)Wang, Liu, Zuo, and Xu]{DBLP:conf/infocom/Wang0Z025}
Junkai Wang, Xutong Liu, Jinhang Zuo, and Yuedong Xu.
\newblock Robust contextual combinatorial multi-armed bandits for unreliable
  network systems.
\newblock In \emph{{INFOCOM}}, pp.\  1--10. {IEEE}, 2025.

\bibitem[Wang et~al.(2021)Wang, Zhang, Singh, Riek, and
  Chaudhuri]{wang2021multitask}
Zirui Wang, Chicheng Zhang, Manish~K. Singh, Laurel~D. Riek, and Kamalika
  Chaudhuri.
\newblock Multitask bandit learning through heterogeneous feedback aggregation.
\newblock In \emph{Proceedings of the 24th International Conference on
  Artificial Intelligence and Statistics}, volume 130 of \emph{Proceedings of
  Machine Learning Research}, pp.\  1531--1539. PMLR, 2021.

\bibitem[Zhang et~al.(2025)Zhang, Zhu, and
  Xie]{DBLP:journals/corr/abs-2507-02762}
Yixuan Zhang, Ruihao Zhu, and Qiaomin Xie.
\newblock Contextual online pricing with (biased) offline data.
\newblock In \emph{{NeurIPS}}, 2025.

\end{thebibliography}
\end{document}